\documentclass{article} % For LaTeX2e
\usepackage[T1]{fontenc}
\ifdefined\pdfsuppressptexinfo\pdfsuppressptexinfo=-1\fi
\ifdefined\pdfinfoomitdate\pdfinfoomitdate=1\fi
\ifdefined\pdftrailerid\pdftrailerid{}\fi
\usepackage{iclr2027_conference,times}

\usepackage{amsmath,amsfonts,bm}

\def\eqref#1{equation~\ref{#1}}
\def\1{\bm{1}}

\DeclareMathAlphabet{\mathsfit}{\encodingdefault}{\sfdefault}{m}{sl}
\SetMathAlphabet{\mathsfit}{bold}{\encodingdefault}{\sfdefault}{bx}{n}

\usepackage{amsmath,amssymb}
\usepackage{booktabs}
\usepackage{array}
\usepackage{graphicx}
\usepackage{float}
\usepackage{capt-of}
\usepackage{pifont}
\usepackage{hyperref}
\usepackage{etoc}  % appendix-only table of contents
\usepackage{url}

\graphicspath{{figures/}}

\newcommand{\method}{\textsc{CARE3R}}
\newcommand{\cas}{\textsc{CAS}}
\newcommand{\tccas}{\cas} % legacy alias: the method was renamed from TCCAS to CAS
\newcommand{\esdcontact}{\textsc{ESD-Contact}}

\definecolor{bestcolor}{HTML}{DDF1D4}
\definecolor{secondcolor}{HTML}{FFFAD3}
\definecolor{thirdcolor}{HTML}{C2DFF0}
\newcommand{\bestcell}[1]{\colorbox{bestcolor}{#1}}
\newcommand{\secondcell}[1]{\colorbox{secondcolor}{#1}}
\newcommand{\thirdcell}[1]{\colorbox{thirdcolor}{#1}}
\newif\ifwithappendix
\withappendixtrue
\newcommand{\appref}[1]{\ifwithappendix Appendix~\ref{#1}\else the supplementary material\fi}

\title{CARE3R: Contact-Aware Feed-Forward 3D\\Reconstruction for Surgical Endoscopy}

\author{%
  \textbf{Beilei Cui\textsuperscript{1}, Yiming Huang\textsuperscript{1}, Zhiwei Fang\textsuperscript{1}, Zhiqing Tang\textsuperscript{1},}\\
  \textbf{Mingwu Su\textsuperscript{1}, Huxin Gao\textsuperscript{1}, Guankun Wang\textsuperscript{1}, Changjing Liu\textsuperscript{1},}\\
  \textbf{Liangjing Shao\textsuperscript{1}, Long Bai\textsuperscript{1}, Hongliang Ren\textsuperscript{1,2,*}}\\[4pt]
  \textsuperscript{1}The Chinese University of Hong Kong, Hong Kong SAR\\
  \textsuperscript{2}Shenzhen Loop Area Institute, China\\
  \textsuperscript{*}Corresponding author
}

\iclrfinalcopy
\begin{document}

\maketitle

\begin{figure}[H]
  \centering
  \includegraphics[width=0.9\textwidth]{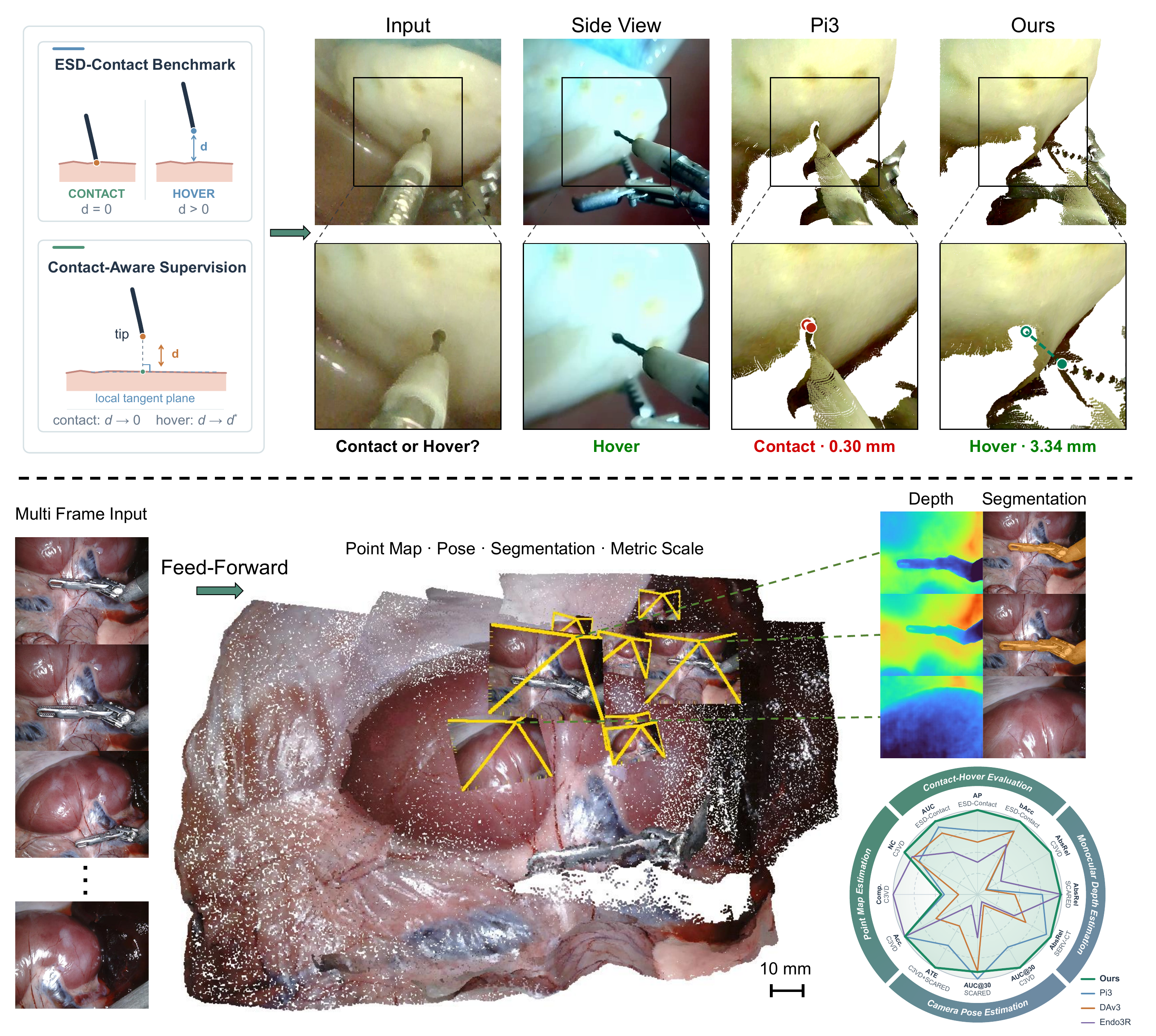}
  \caption{\textbf{CARE3R overview.} \textbf{Top.} The schematic reconstructions illustrate how a small error in tip depth can make a hovering knife appear to touch the tissue. The synchronized side view reveals the gap and helps supervise tip placement during training. \textbf{Bottom.} From monocular RGB frames alone, \method{} predicts metric-scale pointmaps, depth, camera poses, and instrument masks in one feed-forward pass.}
  \label{fig:teaser}
\end{figure}

\begin{abstract}
Three-dimensional reconstruction from endoscopic video supports surgical planning, intraoperative navigation, augmented visualization, and robotic assistance. Yet a reconstruction can be accurate pixel by pixel and still place the instrument tip at the wrong distance from the tissue. Three variants trained with different forms of instrument supervision have nearly identical depth, pose, and reconstruction scores, including similar tissue depth errors on the stereo validation clips. Yet their contact AUCs range from 0.86 to 0.95. Fine-tuning the prediction heads of Depth Anything~3 reduces its C3VD depth error sevenfold, with contact AUC increasing by only 2.6 percentage points, from 79.7\% to 82.3\%. To study this discrepancy, we first introduce \esdcontact{}, a multimodal dataset of ex-vivo endoscopic submucosal dissection (ESD) with synchronized endoscopic and side views, verified contact and hover labels, and resistance recordings for a subset of clips. The benchmark evaluates contact discrimination from geometry reconstructed using monocular RGB. We then propose Contact-Aware Supervision (\cas{}), which uses a stereo depth profile to supervise blade shape and a triangle construction based on the side view to supervise perpendicular tip clearance. Trained with \cas{} on public and in-house data, \method{} predicts metric-scale depth, pointmaps, camera poses, and instrument segmentation in one feed-forward pass. On the \esdcontact{} validation clips, \method{} achieves a mean contact AUC of 0.949, compared with 0.875 for the strongest of eight baselines, while remaining competitive on conventional depth, pose, reconstruction, and segmentation benchmarks. The project page is available at \url{https://beileicui.github.io/CARE3R/}.
\end{abstract}

\etocdepthtag.toc{mainmatter}
\section{Introduction}
\label{sec:introduction}

Three-dimensional perception from endoscopic video is central to computer-assisted minimally invasive surgery. Depth, camera motion, and reconstructed surfaces support surgical planning, intraoperative navigation, augmented visualization, and robotic automation~\citep{guo2025endo3r,allan2021scared,bobrow2023c3vd,cui2024endodac}. Many of these uses depend on where the instrument is relative to the tissue, not only on the shape of either. A reliable estimate of instrument--tissue clearance could inform contact detection, proximity warnings, and geometric feedback for robotic assistance~\citep{attanasio2021autonomy,gruijthuijsen2018haptic}.

Standard geometry metrics average errors over a frame or a trajectory. By contrast, contact depends on a few millimetres between the tip and the tissue beneath it. The pixels around the tip contribute little to a dense depth loss. Without explicit supervision, the predicted tip can move towards the tissue with little change in that loss. We observe this discrepancy across three variants of our model. Their depth, pose, and reconstruction errors are nearly identical, including tissue depth errors on the frames evaluated for contact. Their contact AUCs range from 0.86 to 0.95. Fine-tuning the prediction heads of Depth Anything~3~\citep{lin2025depthanything3} on the same geometry data reduces its C3VD~\citep{bobrow2023c3vd} depth error sevenfold, with contact AUC increasing by only 2.6 percentage points, from 79.7\% to 82.3\%. Several general 3D models~\citep{wang2025pi3,wang2025vggt,lin2025depthanything3} reconstruct a hovering tip close to the tissue surface, making the two states difficult to distinguish.

Endoscopic depth estimation has progressed through self-supervision and domain adaptation~\citep{shao2021selfsupervised,rodriguez2023lightdepth,cui2024endodac,tian2024endoomni,zhou2025endodav,shao2026dae}, scale-aware and online reconstruction~\citep{recasens2021endodepthmotion,guo2025endo3r,cui2025endo3dac}, and neural or Gaussian scene representations~\citep{liu2024endogaussian,xie2024surgicalgaussian,huang2025surgtpgs}. General feed-forward models~\citep{wang2024dust3r,leroy2024mast3r,wang2025vggt,wang2025pi3,lin2025depthanything3} recover multi-view geometry in one pass but face a large domain gap in surgical scenes. These methods focus on overall scene geometry and leave local instrument--tissue clearance unevaluated. To our knowledge, public surgical reconstruction datasets lack the paired geometric and interaction labels needed to study this clearance. Clearance is also hard to label from the endoscope itself, where it is a millimetre-scale depth difference between a thin, specular tip and the tissue behind it. A side view roughly orthogonal to the endoscope axis turns it into a lateral displacement that is much easier to measure.

We address both measurement and learning. We first introduce \textbf{\esdcontact{}}, which records ex-vivo endoscopic submucosal dissection (ESD) on porcine stomachs with synchronized endoscopic and side views, and provides verified contact/hover labels, resistance recordings for instrumented clips, stereo depth, instrument masks, tip locations, and tissue landmarks. On its validation clips we define a contact benchmark that scores contact/hover discrimination from primary-view RGB. We then propose Contact-Aware Supervision (\cas{}), a mesh-free approach that derives fixed supervision targets from stereo depth and side-view observations independently of the model predictions. A profile term aligns the predicted depth profile along the instrument with the stereo profile, anchoring the tip to the measured shape of the instrument without any interaction labels. Contact and hover terms pull the tip onto a local tissue plane in contact frames and, in hover frames, toward a perpendicular clearance above the plane that a triangle construction derives from the side view. With \cas{} and joint training on public and in-house data, we obtain \textbf{\method{}}, a feed-forward model that predicts metric-scale depth, pointmaps, camera poses, and instrument segmentation from monocular RGB at inference (Figure~\ref{fig:teaser}).

Our contributions are threefold:
\begin{itemize}
  \item We quantify the gap between conventional geometric accuracy and contact discrimination. Models with similar depth, pose, reconstruction, and tissue depth errors can differ substantially in their ability to distinguish contact from hover.
  \item We introduce \esdcontact{}, a multimodal endoscopic ESD dataset with synchronized endoscopic and side views, verified contact/hover labels, and local geometric annotations, together with a contact benchmark on its validation clips that measures contact/hover discrimination from primary-view RGB.
  \item We propose \cas{}, a mesh-free supervision method with fixed targets for blade shape and tip clearance. To our knowledge, \method{} is the first feed-forward surgical reconstruction model trained with explicit contact and hover supervision. It improves contact discrimination while remaining competitive on conventional geometry benchmarks.
\end{itemize}

\section{ESD-Contact Dataset and Benchmark}
\label{sec:dataset}

\begin{figure}[t]
  \centering
  \includegraphics[width=0.9\textwidth]{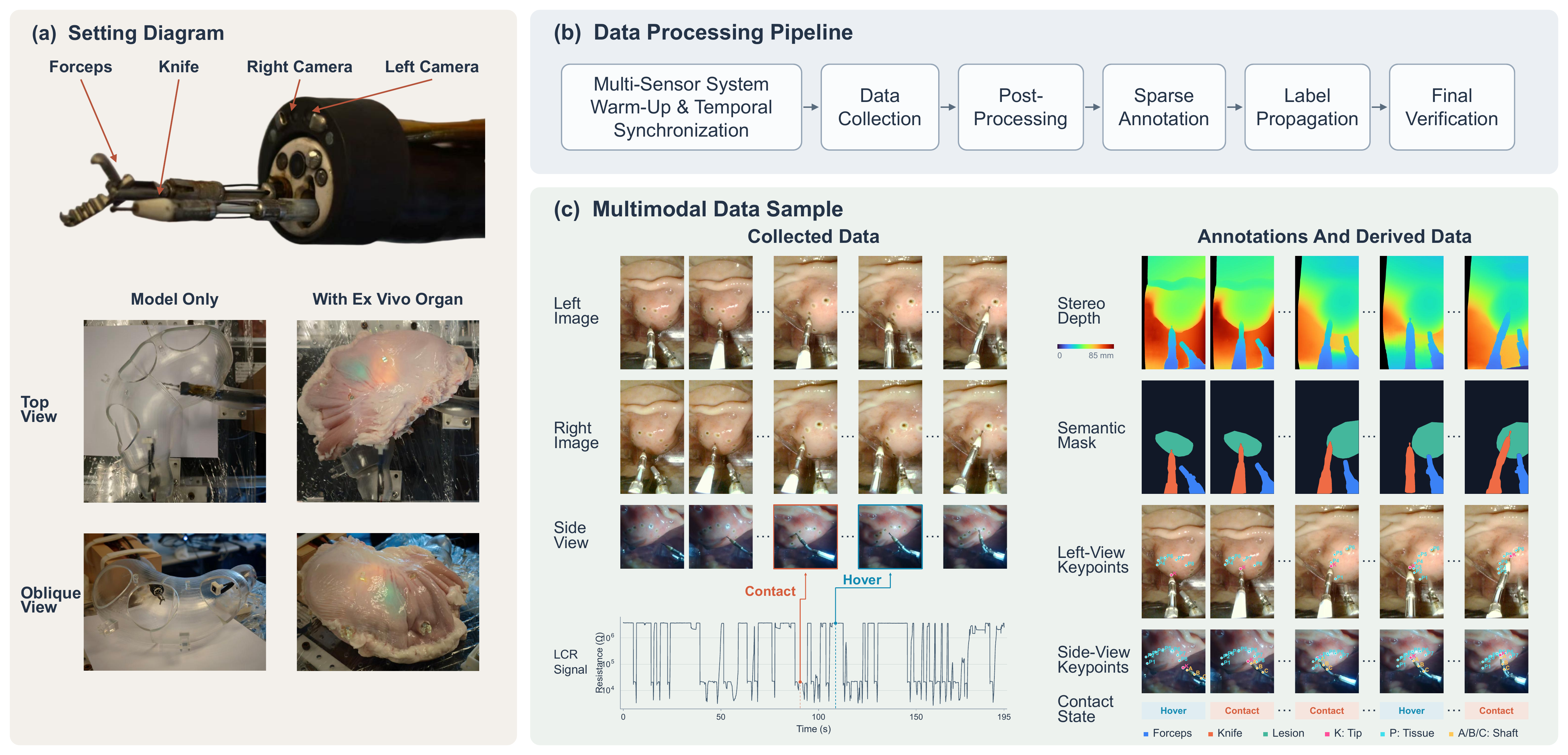}
  \caption{\textbf{ESD-Contact dataset and benchmark.} (a) Multimodal acquisition combines synchronized stereo and side-view imaging with resistance sensing on instrumented clips. (b) The processing pipeline aligns the recordings, propagates annotations, and verifies the labels. (c) Multimodal examples combine images, depth, masks, keypoints, and interaction labels to support the contact benchmark.}
  \label{fig:dataset}
\end{figure}

We introduce \esdcontact{}, a multimodal dataset recorded during ex-vivo endoscopic submucosal dissection on porcine stomachs as the knife moves between contact and hover (Figure~\ref{fig:dataset}). A synchronized camera records the instrument from the side, roughly orthogonal to the endoscope axis. A small tip--tissue separation that is difficult to see along the endoscope's viewing direction becomes visible from the side. Thirteen clips use a stereo endoscope and one uses a monocular endoscope. Three clips also record the electrical resistance between the knife and tissue.

Across nine sessions, we recorded 50,193 frames. After removing out-of-focus and near-duplicate images and retaining sequences in which the interaction could be annotated, we obtained 8,241 frames across 14 clips. Annotators outline the instruments in the primary view and mark the knife tip and corresponding tissue landmarks in both views on a sparse set of frames. They then review the masks and keypoints propagated across each clip. The side view provides the interaction labels. For the three sensor clips, we derive initial labels from the resistance trace. Annotators verify them frame by frame against the side view. FoundationStereo (FS)~\citep{wen2025foundationstereo} estimates primary-view depth from stereo pairs. The paired views and annotations support both geometric supervision and evaluation of contact from monocular RGB. \appref{app:esd-contact} details acquisition, annotation, and clip statistics.

\paragraph{Contact benchmark.}
Pixel-averaged depth errors can miss a local displacement of the knife tip that changes whether it appears to touch the tissue. We reserve three stereo clips and the monocular clip for validation. Of their 2,856 frames, we use the 845 contact and 1,964 hover frames for classification. Every model receives RGB frames from a single endoscopic view. Using the same annotated tip and instrument mask for all methods isolates the effect of reconstruction quality on contact discrimination and allows us to evaluate models without a segmentation head.

From each predicted depth map, we subtract the median depth in a small region around the tip from the median tissue depth in a tip-centred annulus (Equation~\ref{eq:tip-ring-gap}). The annulus excludes instrument and ignored pixels and samples tissue beyond the immediate mask boundary. A hovering tip typically gives a positive axial gap. For stereo clips, we align each frame's prediction to the FS tissue median to obtain a common millimetre scale. The monocular clip retains its native scale. We use the negative gap as the contact score. Our primary metric is the area under the receiver operating characteristic curve (ROC--AUC), averaged over clips. We also report average precision (AP) and measure balanced accuracy (bAcc) at fixed operating points (\appref{app:benchmark}). This axial gap can be computed from any predicted depth map. For training, \cas{} uses clearance perpendicular to the local tissue plane (Section~\ref{sec:tccas}). \textbf{With \esdcontact{}, researchers can assess how well any 3D reconstruction model captures the relative geometry of the instrument tip and surrounding tissue.}

\section{Method}
\label{sec:method}
\label{sec:overview}

\begin{figure}[t]
  \centering
  \includegraphics[width=0.9\textwidth]{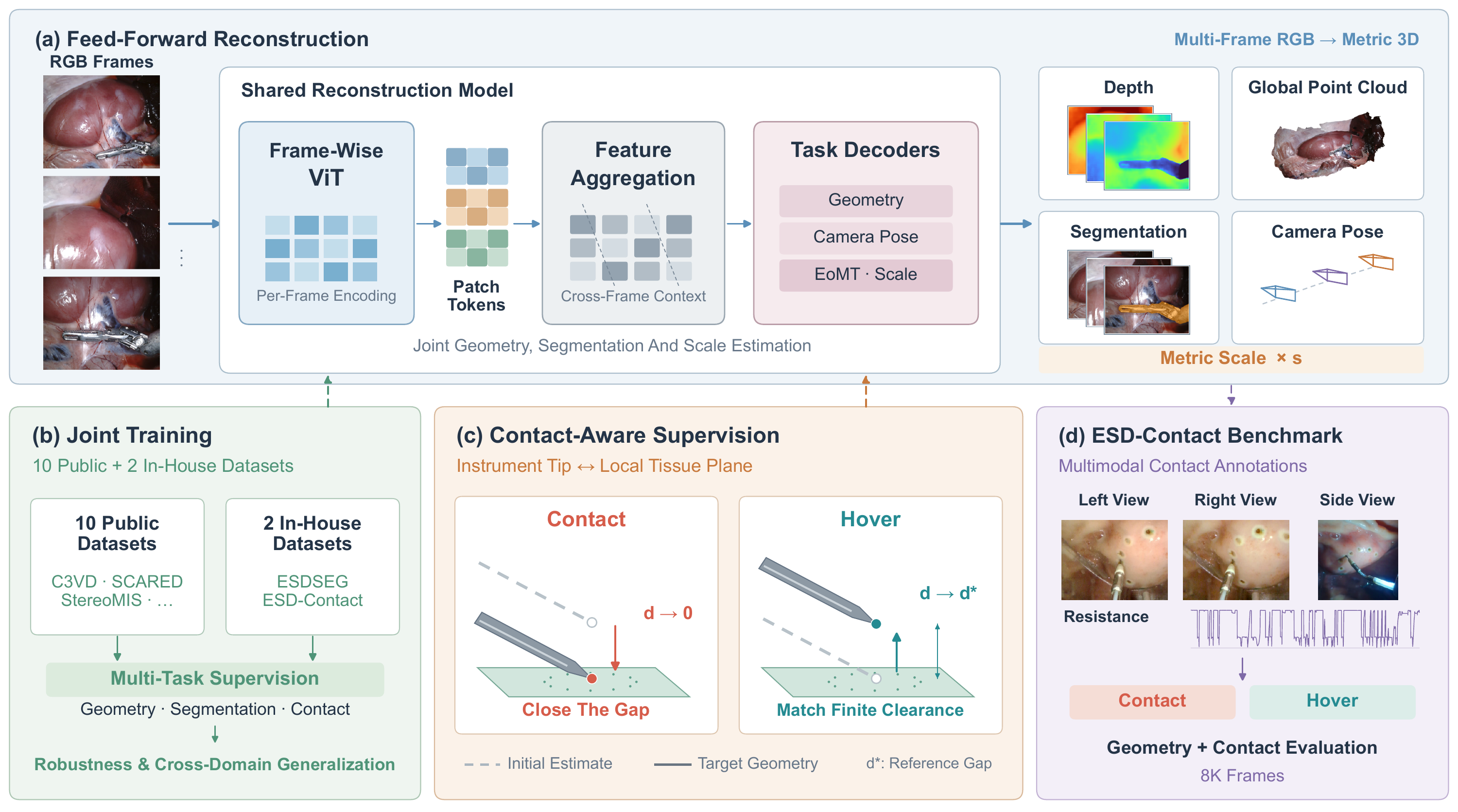}
  \caption{\textbf{CARE3R framework.} (a) A multi-frame encoder and task-specific heads predict metric geometry, camera poses, and instrument segmentation. (b) Joint training combines ten public and two in-house datasets. (c) Contact-Aware Supervision closes the tip--tissue gap on contact and matches a side-view-derived reference during hover. (d) ESD-Contact provides a multimodal benchmark for scene geometry and contact discrimination.}
  \label{fig:framework}
\end{figure}

Figure~\ref{fig:framework} gives an overview of \method{}. Section~\ref{sec:model-architecture} describes the feed-forward architecture, which maps a set of primary-view frames in one pass to a metric pointmap, camera poses, an instrument mask, and a per-sequence metric scale. Section~\ref{sec:tccas} introduces Contact-Aware Supervision, which converts the interaction states and the side-view measurements into clearance and blade-profile targets for the instrument. Section~\ref{sec:model-training} states the training objective, which combines these terms with the base geometric and segmentation losses over the joint training mixture.

\subsection{Model}
\label{sec:model-architecture}

Given $N$ primary-view RGB frames $\{I_i\}_{i=1}^{N}$, \method{} predicts in one feed-forward pass a global pointmap $\widehat P_i^{g}$, a camera-to-world pose $\widehat T_i$, instrument mask and class logits $\widehat M_i$ and $\widehat Y_i$, and a dense confidence $\widehat C_i$ for every frame, together with one positive metric scale $\widehat s$ that converts the canonical pointmaps of the sequence to millimetres. The frames are patchified by a DINOv2-style encoder~\citep{oquab2024dinov2}, and every frame receives one camera token and 16 register tokens. A 24-level VGGT-$\Omega$ aggregator~\citep{wang2026vggtomega} alternates within-frame and inter-frame attention blocks, and features from four of its levels feed the heads. Dense and camera heads predict depth, confidence, pose, and intrinsics, from which the local and global pointmaps are formed. A learnable scale query attends to the register and patch tokens to predict $\widehat s$. An EoMT-style query head~\citep{kerssies2025eomt} predicts instrument masks and classes. Details are in \appref{app:base-model}.

\subsection{Contact-Aware Supervision}
\label{sec:tccas}

\cas{} supervises the instrument with fixed targets computed offline from the side view and the stereo reference. Contact labels set the target clearance to zero. For hover frames, we derive a perpendicular clearance target from the side-view distance and local tissue geometry. The profile term uses the stereo depth profile to supervise blade shape relative to the shaft. When the triangle construction admits two possible clearances, we use the larger feasible solution (\appref{app:triangle}).

\noindent
\begin{minipage}[c]{0.46\linewidth}
\paragraph{Contact and hover terms.}
A pointmap has no explicit surface, unlike the meshes used to model hand--object contact~\citep{grady2021contactopt}, so we fit an oriented plane $(c_i,n_i)$ to predicted tissue points sampled on two rings around the annotated tip, excluding instrument pixels. The fitted points are detached, so the plane does not move with the tip. The predicted clearance is the signed distance from the predicted tip point $p_i^{\mathrm{tip}}$ to this plane,
\begin{equation}
  \widehat d_i^{\perp}=(p_i^{\mathrm{tip}}-c_i)^{\top}n_i,
  \label{eq:main-pred-clearance}
\end{equation}
% Code: Pi3_train/care3r/models/loss.py, ContactPlaneLoss.forward (signed).
which is positive when the tip lies on the camera-facing side of the tissue. Contact frames drive $\widehat d_i^{\perp}$ to zero, and hover frames drive it to a clearance measured with the side view.

\medskip
\paragraph{Hover target.}
The annotated primary-view tip defines a unit camera ray $\hat{\mathbf r}_i$, but its depth is unknown. Let $A_i$ be the tip on this ray and $C_{ij}$ a tissue landmark back-projected from the stereo depth. The side view provides their point-to-point distance $d_{ij}^{\mathrm{side}}=|A_iC_{ij}|$. An offline reference plane $\Pi_i^\star=(c_i^\star,n_i^\star)$, fitted to the stereo depth around the tip, intersects the ray at $B_i$.
\end{minipage}\hfill
\begin{minipage}[c]{0.51\linewidth}
  \centering
  \includegraphics[width=\linewidth]{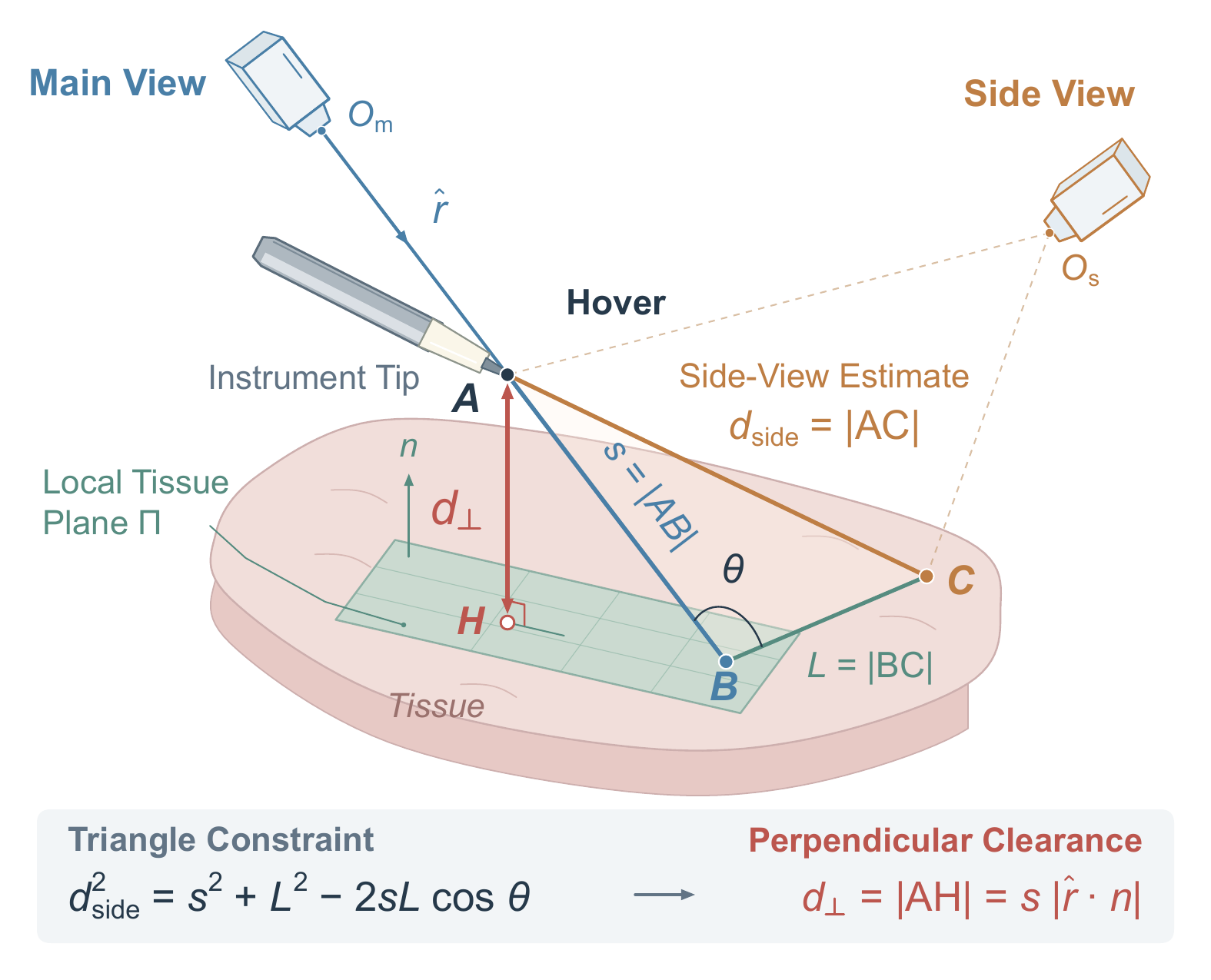}
  \captionof{figure}{\textbf{Triangle construction for hover.} The side-view estimate $d_{\rm side}=|AC|$ and stereo tissue geometry determine feasible locations of the tip $A$ on the primary-view ray. The target $d_\perp$ is the perpendicular distance from the chosen tip location to the stereo-derived tissue plane~$\Pi$.}
  \label{fig:triangle}
\end{minipage}

\noindent With $L_{ij}=|B_iC_{ij}|$ and $\theta_{ij}=\angle A_iB_iC_{ij}$ as in Figure~\ref{fig:triangle}, we obtain
\begin{align}
  B_i&=\frac{(c_i^\star)^\top n_i^\star}{\hat{\mathbf r}_i^\top n_i^\star}\,\hat{\mathbf r}_i,
  \qquad
  \cos\theta_{ij}=\frac{(-\hat{\mathbf r}_i)^\top(C_{ij}-B_i)}{L_{ij}}.
  \label{eq:triangle-geometry}
\end{align}
With the tip on the camera-facing side of $B_i$, the larger law-of-cosines root (\appref{app:triangle}) gives its displacement along the ray, whose projection onto the plane normal is the hover target:
\begin{align}
  s_{ij}
  &=L_{ij}\cos\theta_{ij}
    +\sqrt{(d_{ij}^{\mathrm{side}})^2
      -L_{ij}^2(1-\cos^2\theta_{ij})}, \nonumber\\
  d^{\perp}_{ij}
  &=s_{ij}\,|\hat{\mathbf r}_i^{\top}n_i^{\star}|
   =|A_iH_{ij}|,
  \label{eq:main-triangle-target}
\end{align}
% Code: .claude/_precompute_dperp.py, computations of disc, AB, and dp.
where $H_{ij}$ is the foot of the perpendicular from $A_i$ to $\Pi_i^\star$, so $d^{\perp}_{ij}$ has the same meaning as $\widehat d_i^{\perp}$. The targets are computed offline without primary-view tip depth and stay fixed during training; the side view is not needed at inference.

Let $t_i$ be the target of the landmark closest to the tip in the side view, converted to pointmap units, and $e_i=\widehat d_i^{\perp}-t_i$. The contact and hover terms are
\begin{align}
  \mathcal L_{\mathrm{contact}}
  &=\operatorname{WM}\!\left(\mathcal{H}_{0.1}(\widehat d^{\perp}),\,m^c\right), \nonumber\\
  \mathcal L_{\mathrm{hover}}
  &=\operatorname{WM}\!\left(
      \mathcal{H}_{0.1}\!\left(
        \operatorname{sign}(e)\,[\,|e|-0.2|t|\,]_+
      \right),\,m^h\right),
  \label{eq:main-tccas-loss}
\end{align}
% Code: Pi3_train/care3r/models/loss.py, ContactPlaneLoss.forward (contact_per,
% band, hover_per, hover_w); esd_stereo_dataset.py (hover_target='d_perp').
where $\operatorname{WM}$ is a masked mean, $\mathcal{H}_{0.1}$ the Huber loss (threshold in pointmap units), and $m^c$, $m^h$ select valid contact and hover frames. The 20\% dead band absorbs target noise, and larger errors are penalized symmetrically.

\paragraph{Profile term.}
A clearance loss on the tip alone is under-determined: the network can satisfy it by bending the tip instead of moving the instrument, especially when dense depth regression holds the rest of the blade in place. We therefore release the instrument from dense depth regression (Section~\ref{sec:model-training}) and supervise its shape instead. Along the knife axis, oriented towards the annotated tip, we average the predicted depth $\bar z_{ik}$ and the stereo depth $\bar z^{\mathrm{FS}}_{ik}$ in bins $k$, subtract from each profile its mean over the shaft bins, and compare the two profiles on the tip bins:
\begin{equation}
  \mathcal L_{\mathrm{profile}}
  =\operatorname{WM}_{i,k}\!\left(\left[\,\bigl|(\bar z_{ik}-\bar z_i^{\mathrm{shaft}})-(\bar z^{\mathrm{FS}}_{ik}-\bar z_i^{\mathrm{FS,shaft}})\bigr|-\epsilon_{\mathrm p}\,\right]_+,\ \nu_{ik}\right),
  \label{eq:main-profile-loss}
\end{equation}
% Code: Pi3_train/care3r/models/loss.py, BladeMonotonicLoss.forward (ref='fs').
where $\nu_{ik}$ selects valid tip bins and $\epsilon_{\mathrm p}=0.2$\,mm. Centring on the shaft makes the term constrain the shape of the instrument but not its placement, which is left to the contact and hover terms. It needs no interaction label; the annotated tip only orients the knife axis.

\subsection{Training Objective}
\label{sec:model-training}
\label{sec:shape-constraints}

\method{} is trained jointly on twelve datasets, ten public and two in-house (ESDSEG and \esdcontact{}), each contributing the geometry, camera, and segmentation labels it provides (\appref{app:training-data}). On \esdcontact{}, FS supplies the dense depth and normals, the tissue geometry of the triangle construction, and the reference profile. The base objective is
\begin{equation}
  \mathcal{L}_{\mathrm{base}}
  = \mathcal{L}_{\mathrm{point}}
  + 0.1\,\mathcal{L}_{\mathrm{cam}}
  + \lambda_{\mathrm{seg}}\mathcal{L}_{\mathrm{seg}},
  \label{eq:main-base-loss}
\end{equation}
where $\mathcal{L}_{\mathrm{point}}$ combines confidence-weighted, trimmed point regression with normal and scale supervision (\appref{app:base-model}). We group three adjustments to the geometry supervision in $\Delta_{\mathrm{geom}}$ and write the full objective as
\begin{equation}
  \mathcal L
  =\mathcal L_{\mathrm{base}}
    +\lambda_{\mathrm{c}}\bigl(\mathcal L_{\mathrm{contact}}+\mathcal L_{\mathrm{hover}}+\Delta_{\mathrm{geom}}\bigr)
    +\lambda_{\mathrm{p}}\mathcal L_{\mathrm{profile}},
  \label{eq:main-total-loss}
\end{equation}
% Code: Pi3_train/care3r/models/loss.py, PointLoss.forward and Care3rLoss.forward;
% Pi3_train/train_contact_v2.sh, REL/FLOOR/NORM/MONOFS/CONTACT_W;
% Pi3_train/configs/px_e1_oldsplit_ft.yaml, loss and hover_target.
with $\lambda_{\mathrm{seg}}=1$, $\lambda_{\mathrm{c}}=3$, and $\lambda_{\mathrm{p}}=0.3$.

REL excludes instrument pixels from point regression on \esdcontact{}, allowing the contact and hover terms to move the instrument as a whole. NORM increases the weight of normal supervision from 1 to 20, including on the instrument. FLOOR penalizes hover clearances below 1.04\,mm. We set $\Delta_{\mathrm{geom}}=\Delta_{\mathrm{point}}/\lambda_{\mathrm{c}}+\mathcal L_{\mathrm{floor}}$, where $\Delta_{\mathrm{point}}$ is the change in point loss due to REL and NORM (\appref{app:loss-details}). We convert millimetre targets and tolerances to pointmap units using a per-sequence normalization factor. We ablate these adjustments in \appref{app:additional-ablations}. At inference the model takes only RGB frames.

\section{Experiments}
\label{sec:experiments}

We evaluate \method{} on instrument--tissue contact (Section~\ref{sec:exp-contact}), analyse the contribution of instrument supervision (Section~\ref{sec:exp-ablation}), and compare depth, camera pose, and reconstruction (Section~\ref{sec:exp-geometry}). We use the released weights of Pi3~\citep{wang2025pi3}, Depth Anything~3 (DAv3)~\citep{lin2025depthanything3}, VGGT-$\Omega$~\citep{wang2026vggtomega}, VGGT~\citep{wang2025vggt}, Fast3R~\citep{yang2025fast3r}, DUSt3R with global alignment~\citep{wang2024dust3r}, and Endo3R~\citep{guo2025endo3r}. To examine the effect of domain adaptation, we fine-tune the prediction heads of DAv3 on our geometry data without contact supervision. We refer to this variant as DAv3 (FT).

\subsection{Instrument--Tissue Contact}
\label{sec:exp-contact}

Each model reconstructs the same monocular RGB sequences. We measure the axial gap between the tip and the surrounding tissue from each model's depth map (Equation~\ref{eq:tip-ring-gap}). The annulus samples tissue beyond the immediate instrument boundary, reducing sensitivity to the exact mask contour.

Across the four \esdcontact{} validation clips, \method{} achieves a mean contact AUC of 0.9489 and AP of 0.881, compared with 0.8746 and 0.665 for the strongest baseline, Pi3 (Table~\ref{tab:contact}). \method{} leads in both camera domains, with a mean AUC of 0.9639 on the three in-domain clips and an AUC of 0.9041 on the out-of-domain clip (Clip 011). On this new endoscope, the strongest baseline is DAv3 at 0.8599. On the in-domain clips, the predicted gaps also correlate more strongly with FS (Spearman $\rho=0.859$ for \method{} and 0.741 for Pi3).

\method{} leads in nine of the ten metrics reported in Table~\ref{tab:contact}. At $0.5$\,mm, Pi3 achieves higher in-domain bAcc than \method{} (0.782 vs.\ 0.763). \method{} identifies 97.5\% of hover frames and 55.1\% of contact frames, with contact recall falling to 29.2\% on Clip 005. This difference between ranking and classification highlights the importance of calibrating the gap across recording conditions.

\begin{table}[t]
  \centering
  \caption{\textbf{Contact discrimination performance on \esdcontact{} validation clips.} We recorded three in-domain clips with the stereo endoscope used for \esdcontact{} training and one out-of-domain clip with a different monocular endoscope. All models receive monocular RGB. AUC and AP are clip means. Balanced accuracy pools frames at $g\leq0.5$\,mm in-domain after FS alignment and $g/Z^{\mathrm{ring}}\leq0.01$ out-of-domain or across all clips. Spearman $\rho$ averages correlations with FS over the in-domain clips, where FS scores 0.9464 AUC, 0.743 AP and 0.858 bAcc. Colours mark the \bestcell{best}, \secondcell{second} and \thirdcell{third} model in each column before rounding.}
  \label{tab:contact}
  \setlength{\tabcolsep}{3pt}
  \resizebox{0.9\linewidth}{!}{%
  \begin{tabular}{l ccc cccc ccc}
    \toprule
    & \multicolumn{3}{c}{All clips} & \multicolumn{4}{c}{In-domain} & \multicolumn{3}{c}{Out-of-domain} \\
    \cmidrule(lr){2-4} \cmidrule(lr){5-8} \cmidrule(lr){9-11}
    Method & AUC & AP & bAcc & AUC & AP & bAcc & $\rho$ & AUC & AP & bAcc \\
    \midrule
    Endo3R & 0.5499 & 0.337 & 0.532 & 0.5455 & 0.243 & 0.500 & 0.113 & 0.5632 & 0.620 & 0.542 \\
    DUSt3R+GA & 0.5784 & 0.385 & 0.567 & 0.5235 & 0.258 & 0.534 & 0.118 & 0.7430 & 0.765 & 0.694 \\
    Fast3R & 0.6993 & 0.398 & 0.536 & 0.6754 & 0.282 & 0.609 & 0.468 & 0.7709 & 0.746 & 0.543 \\
    VGGT & 0.7712 & 0.494 & 0.572 & 0.7830 & 0.415 & 0.717 & 0.586 & 0.7357 & 0.732 & 0.498 \\
    DAv3 & 0.7974 & 0.547 & 0.674 & 0.7766 & 0.445 & 0.704 & 0.466 & \secondcell{0.8599} & \thirdcell{0.854} & \secondcell{0.722} \\
    DAv3 (FT) & 0.8231 & 0.565 & 0.649 & 0.8214 & 0.465 & 0.717 & 0.631 & 0.8282 & \secondcell{0.868} & 0.652 \\
    VGGT-$\Omega$ & \thirdcell{0.8306} & \thirdcell{0.590} & \secondcell{0.698} & \thirdcell{0.8302} & \thirdcell{0.511} & \thirdcell{0.746} & \thirdcell{0.637} & \thirdcell{0.8316} & 0.826 & \thirdcell{0.709} \\
    Pi3 & \secondcell{0.8746} & \secondcell{0.665} & \thirdcell{0.674} & \secondcell{0.8919} & \secondcell{0.624} & \bestcell{0.782} & \secondcell{0.741} & 0.8226 & 0.788 & 0.613 \\
    \method{} (Ours) & \bestcell{0.9489} & \bestcell{0.881} & \bestcell{0.777} & \bestcell{0.9639} & \bestcell{0.875} & \secondcell{0.763} & \bestcell{0.859} & \bestcell{0.9041} & \bestcell{0.902} & \bestcell{0.791} \\
    \bottomrule
  \end{tabular}}
\end{table}
% Source: stats/table1.csv (metrics_b.py, columns ranked before rounding).

\begin{figure*}[t]
  \centering
  \includegraphics[width=\textwidth]{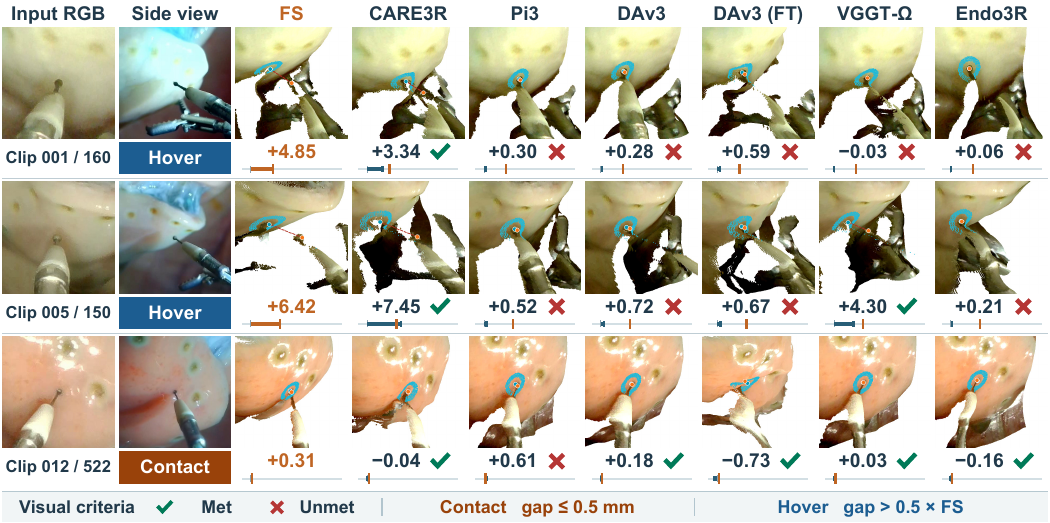}
  \caption{\textbf{Qualitative examples of tip--tissue geometry reconstructed from monocular RGB.} The side view gives the annotated state. Cyan marks sampled tissue and orange marks the tip. Bars show signed axial gaps in mm on a shared scale ($-2$ to $+20$), with orange ticks at the FS reference. Checks indicate tip proximity ($g\leq0.5$\,mm) in contact examples and clear separation ($g>g_{\mathrm{FS}}/2$) in hover examples. Crosses mark gaps that fall outside these criteria. These marks apply only to the examples shown. The hover criterion has no upper bound.}
  \label{fig:closeups}
\end{figure*}

\begin{figure*}[t]
  \centering
  \includegraphics[width=0.8\textwidth]{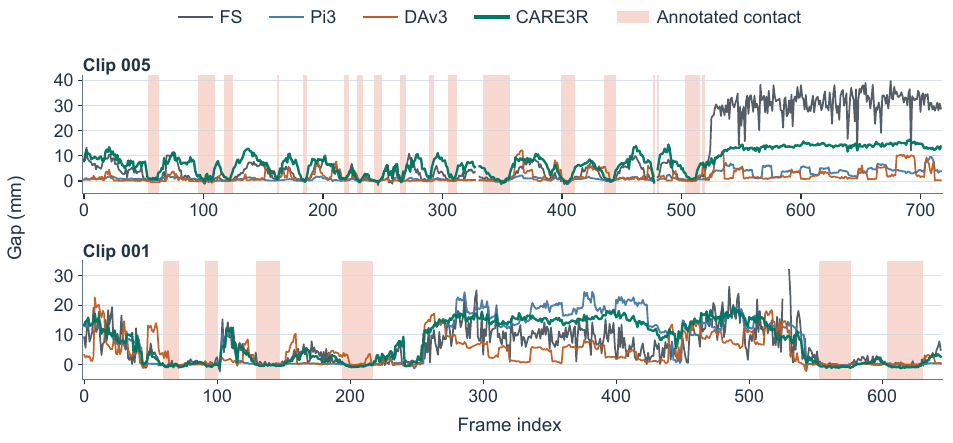}
  \caption{\textbf{Signed axial gaps on two validation clips.} Shading marks annotated contact. Lines show unsmoothed, FS-aligned predictions and the stereo reference. Missing readings break the lines. From frame 525 of Clip 005, both \method{} and Pi3 identify sustained hover but predict smaller gaps than FS.}
  \label{fig:timeline}
\end{figure*}

\begin{figure}[t]
  \centering
  \begin{minipage}[t]{0.45\textwidth}
    \vspace{0pt}
    \centering
    \includegraphics[width=\linewidth]{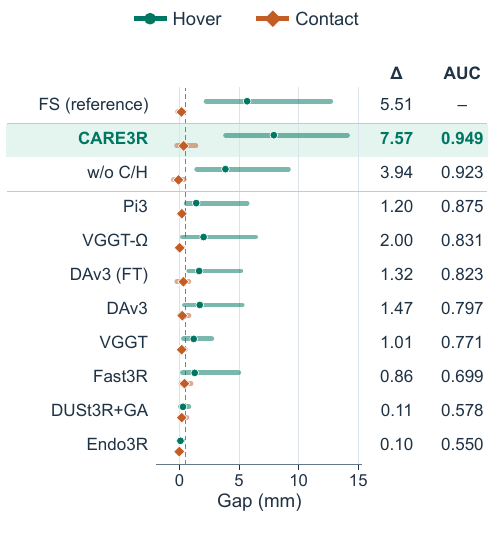}
    \caption{\textbf{Gap distributions on 2,115 common stereo frames.} Markers and bars show medians and interquartile ranges. $\Delta$ is the hover median minus the contact median (mm). The dashed line marks 0.5\,mm. AUC averages all four clips.}
    \label{fig:distributions}
  \end{minipage}\hfill
  \begin{minipage}[t]{0.48\textwidth}
    \vspace{0pt}
    % Body text placed beside Fig. 7, which it discusses, so that the column is filled.
    {\raggedright\textbf{Separation of contact and hover.}\enspace Adding contact and hover supervision increases the difference between median gaps from 3.94 to 7.57\,mm (Figure~\ref{fig:distributions}). Among the baselines, VGGT-$\Omega$ achieves the largest separation (2.00\,mm). The separation for \method{} exceeds that of FS (5.51\,mm), partly because its median hover gap is larger (7.91 vs.\ 5.67\,mm). This separation measures how far apart the two states lie in the predicted depth maps.\par}

    \vspace{0.6\baselineskip}
    \centering
    \captionof{table}{\textbf{Stage-2 instrument supervision.} All variants use REL and NORM. C/H adds contact and hover supervision with the hover floor. Tissue AbsRel averages per-clip median errors against FS on in-domain clips. The line variant also differs in pose supervision (\appref{app:training-data}).}
    \label{tab:components}
    \setlength{\tabcolsep}{3pt}
    \resizebox{\linewidth}{!}{%
    \begin{tabular}{l ccc c}
      \toprule
      & \multicolumn{3}{c}{Contact AUC $\uparrow$} & Tissue \\
      \cmidrule(lr){2-4}
      Supervision & All & In-dom. & Out-dom. & AbsRel $\downarrow$ \\
      \midrule
      REL + line profile & 0.860 & 0.863 & 0.849 & 0.1225 \\
      REL + FS profile & 0.923 & 0.940 & 0.872 & 0.1220 \\
      REL + FS profile + C/H & 0.949 & 0.964 & 0.904 & 0.1222 \\
      \bottomrule
    \end{tabular}}
  \end{minipage}
\end{figure}
% Source: stats/all.csv, ctv2_noct_line, ctv2_noct_fs, ctv2_main_fs_fix.
% Tissue and other geometry metrics: Results_from_h20/SUMMARY_all.md, Sec. 11.

\paragraph{Qualitative and temporal behaviour.}
Figure~\ref{fig:closeups} illustrates why contact classification alone can obscure differences in geometry. In the two hover examples, \method{} predicts gaps of $+3.34$ and $+7.45$\,mm, compared with $+4.85$ and $+6.42$\,mm for FS. On frame 150 of Clip 005, Pi3, DAv3 and DAv3 (FT) predict gaps of $+0.52$, $+0.72$ and $+0.67$\,mm. All three exceed the stereo operating point of $0.5$\,mm and thus indicate hover. The crosses in Figure~\ref{fig:closeups} highlight how much these gaps compress the apparent separation, each to less than half the FS reference. In the contact example, \method{} predicts $-0.04$\,mm and FS gives $+0.31$\,mm. \appref{app:contact-figures} shows additional examples.

Figure~\ref{fig:timeline} shows how \method{} reconstructs the tip--tissue gap over time from single-view inputs in Clips 005 and 001. The gap narrows when the tip touches the tissue and widens again as the tip lifts away. During the longest hover interval in each clip, \method{} maintains a clear separation in most frames even as the instrument moves. In Clip 005, the median gap over this interval is 13.80\,mm for \method{}, compared with 4.00\,mm for Pi3 and 1.76\,mm for DAv3. In Clip 001, \method{} and Pi3 predict similar median gaps, but the gap falls into the contact range in only 7 of 333 frames for \method{}, compared with 30 for Pi3 and 41 for DAv3.

\subsection{Component Analysis}
\label{sec:exp-ablation}

Table~\ref{tab:components} compares three variants initialized from the same stage-1 model. With the FS blade profile fixed, adding contact and hover supervision improves AUC on every clip, with gains ranging from 0.0185 to 0.0326. The mean gain is 0.0258 (paired 95\% bootstrap interval $[0.0179,0.0344]$, \appref{app:robustness}), while tissue AbsRel changes from 0.1220 to 0.1222. All three variants have similar C3VD depth (AbsRel 0.0698--0.0699), pose (AUC@30 of 62.1--63.1) and reconstruction quality (normal consistency 0.726).

The variant that measures the blade profile relative to its predicted shaft line achieves 0.8598 AUC and a median hover gap of 0.68\,mm on the common in-domain frames. Both the blade profile and pose supervision vary in this comparison, so their individual effects cannot be isolated. \appref{app:additional-ablations} examines how the remaining loss terms affect surface smoothness and conventional geometry metrics.

\subsection{Depth, Pose, and Reconstruction}
\label{sec:exp-geometry}
\label{sec:exp-depth}
\label{sec:exp-pose}
\label{sec:exp-reconstruction}
\label{sec:exp-finetune}
\label{sec:exp-segmentation}

Table~\ref{tab:geometry} reports median-scaled single-image depth, relative pose, and C3VD reconstruction after Sim(3)~\citep{umeyama1991least} and ICP~\citep{besl1992icp} alignment (\appref{app:task-protocols}). We evaluate C3VD and SCARED on sequences excluded from training. SERV-CT~\citep{edwards2021servct}, an ex-vivo porcine dataset with CT-derived reference depth, is outside our training data.

\begin{table}[t]
  \centering
  \caption{\textbf{Depth, pose, and reconstruction performance.} Depth: median-scaled single-image AbsRel ($\downarrow$) and $\delta_1$ ($\uparrow$). Pose: AUC@30 (\%, $\uparrow$) and Sim(3)-aligned ATE (mm, $\downarrow$). Reconstruction: per-sequence medians of accuracy and completion (mm, $\downarrow$) and of normal consistency (N.C., $\uparrow$) on C3VD. Colors mark the top three as in Table~\ref{tab:contact}.}
  \label{tab:geometry}
  \setlength{\tabcolsep}{2.5pt}
  \resizebox{0.9\linewidth}{!}{%
  \begin{tabular}{l cc cc cc cc cc ccc}
    \toprule
    & \multicolumn{6}{c}{Depth} & \multicolumn{4}{c}{Pose} & \multicolumn{3}{c}{Reconstruction} \\
    \cmidrule(lr){2-7} \cmidrule(lr){8-11} \cmidrule(lr){12-14}
    & \multicolumn{2}{c}{C3VD} & \multicolumn{2}{c}{SCARED} & \multicolumn{2}{c}{SERV-CT} & \multicolumn{2}{c}{C3VD} & \multicolumn{2}{c}{SCARED} & \multicolumn{3}{c}{C3VD} \\
    \cmidrule(lr){2-3} \cmidrule(lr){4-5} \cmidrule(lr){6-7} \cmidrule(lr){8-9} \cmidrule(lr){10-11} \cmidrule(lr){12-14}
    Method & AbsRel & $\delta_1$ & AbsRel & $\delta_1$ & AbsRel & $\delta_1$ & AUC & ATE & AUC & ATE & Acc. & Comp. & N.C. \\
    \midrule
    VGGT & 0.617 & 0.267 & 0.064 & 0.970 & 0.076 & \thirdcell{0.966} & 7.6 & 6.47 & 62.7 & 2.51 & 4.10 & 11.11 & 0.569 \\
    Fast3R & 0.645 & 0.271 & 0.125 & 0.840 & 0.138 & 0.822 & 23.5 & 5.54 & 40.1 & 5.17 & 2.42 & 8.19 & 0.575 \\
    DUSt3R+GA & 0.600 & 0.302 & 0.117 & 0.853 & 0.113 & 0.881 & 20.3 & 4.27 & 37.7 & 9.71 & 2.08 & 5.93 & 0.592 \\
    Endo3R & \thirdcell{0.220} & \thirdcell{0.711} & \bestcell{0.047} & \bestcell{0.993} & 0.119 & 0.849 & 6.2 & 8.29 & 38.5 & 9.33 & \secondcell{1.85} & \secondcell{2.13} & \thirdcell{0.649} \\
    VGGT-$\Omega$ & 0.607 & 0.285 & \thirdcell{0.060} & 0.971 & \bestcell{0.052} & \bestcell{0.997} & \thirdcell{33.9} & \secondcell{2.36} & \bestcell{75.8} & \bestcell{1.17} & 2.02 & 6.15 & 0.607 \\
    DAv3 (FT) & \secondcell{0.089} & \secondcell{0.938} & 0.097 & 0.904 & 0.081 & 0.942 & 17.7 & 6.30 & 60.1 & 1.76 & \secondcell{1.85} & \bestcell{2.09} & \secondcell{0.709} \\
    DAv3 & 0.633 & 0.270 & 0.107 & 0.884 & 0.091 & 0.928 & 9.1 & 4.81 & 68.1 & \secondcell{1.22} & 3.24 & 9.47 & 0.639 \\
    Pi3 & 0.580 & 0.292 & 0.062 & \thirdcell{0.979} & \thirdcell{0.063} & \secondcell{0.984} & \secondcell{45.3} & \thirdcell{2.43} & \secondcell{75.0} & \thirdcell{1.30} & \bestcell{1.84} & 5.41 & 0.579 \\
    \method{} (Ours) & \bestcell{0.070} & \bestcell{0.961} & \secondcell{0.048} & \secondcell{0.992} & \secondcell{0.060} & \secondcell{0.984} & \bestcell{63.1} & \bestcell{0.61} & \thirdcell{68.8} & 1.99 & \thirdcell{1.86} & \thirdcell{4.96} & \bestcell{0.726} \\
    \bottomrule
  \end{tabular}}
\end{table}
% Source: Results_from_h20/SUMMARY_all.md, Sections 3.2-3.5 and 11.
% DAv3 (FT): protocol_B/DAv3_FT_ren8_rerun/results/geometry.csv. Geometry rankings use displayed values.

\method{} achieves the lowest C3VD depth error and the highest C3VD pose AUC and normal consistency. Pi3, Endo3R, and DAv3 (FT) have slightly lower predicted-to-reference reconstruction errors, and DAv3 (FT) and Endo3R provide better surface coverage. Endo3R leads on SCARED depth and VGGT-$\Omega$ on SERV-CT depth and SCARED pose. On SCARED, Pi3 also achieves higher pose AUC and lower ATE than \method{}, and both DAv3 variants achieve lower ATE. Per-image scaling isolates depth shape from scale calibration. Without scaling, \method{} obtains AbsRel of 0.127, 0.131 and 0.295 on C3VD, SCARED and SERV-CT, respectively.

Fine-tuning DAv3 reduces C3VD AbsRel from 0.633 to 0.089 and improves all three reconstruction metrics. The corresponding gain in contact AUC is smaller, from 0.7974 to 0.8231, leaving a gap of 12.58 percentage points to \method{} (Table~\ref{tab:contact}). This contrast complements the component analysis, where explicit contact supervision improves discrimination with little change in depth accuracy. On instrument segmentation, \method{} leads on ESDSEG and zero-shot Kvasir-Instrument~\citep{jha2021kvasirinstrument} and ranks second to SAM2.1~\citep{ravi2025sam2} on EndoVis18 and \esdcontact{} (\appref{app:segmentation}).

\section{Conclusion}
\label{sec:conclusion}

Endoscopic reconstruction should preserve the spatial relation between instruments and tissue as well as overall scene geometry. We introduced \esdcontact{} to evaluate this relation and trained \method{} with explicit supervision for contact, hover clearance, and blade shape. Given monocular RGB sequences from the four \esdcontact{} validation clips, \method{} achieved a mean contact AUC of 0.949, compared with 0.875 for the strongest of eight baselines, while remaining competitive on conventional geometry benchmarks. Future work will focus on more robust blade reconstruction, better clearance calibration, and contact estimation without annotated tips or masks.

\section{Acknowledgments}
\label{sec:acknowledgments}
This work is supported by the Ministry of Science and Technology (MOST) of China Key Project 2025YFE0122500, 2024YFE0216200 \& Innovation and Technology Fund (ITF) of Hong Kong SAR (ITFMHP/185/24) Hong Kong Research Grants Council (RGC) General Research Fund (GRF 14204524, 14203323, 14206125), Research Impact Fund (RIF R4020-22) Research Grants Council (RGC) - Strategic Topics Grant (STG 1/M-405/25-N).

\section*{AI use statement}
Generative AI tools assisted with manuscript organization, language editing, evaluation scripts, figure preparation, and consistency checks. The authors are responsible for the methods, results, interpretations, and final text.

\bibliographystyle{iclr2027_conference}
\bibliography{iclr2027_conference}

\ifwithappendix
\clearpage
\appendix
\etocdepthtag.toc{appendix}
\etocsettagdepth{mainmatter}{none}
\etocsettagdepth{appendix}{subsection}
\etocsettocstyle{\section*{Appendix Contents}}{}
\tableofcontents

\section{Implementation and Evaluation Details}
\label{app:implementation}

\subsection{Feedforward Architecture and Base Objective}
\label{app:base-model}

\paragraph{Shared representation and outputs.}
The input frames are patchified with patch size 16 and processed jointly by a 24-level VGGT-$\Omega$ aggregator whose within-frame and inter-frame blocks alternate; selected inter-frame blocks restrict cross-frame attention to the camera and register tokens, and the outputs of four levels are concatenated for the heads. A dense head predicts a positive canonical-scale depth $\widehat{D}_i$ and confidence $\widehat{C}_i$, while a camera head predicts a camera-to-world transform $\widehat{T}_i$ and intrinsics $\widehat{K}_i$. We unproject each depth map as
\begin{equation}
  \widehat{P}^{\ell}_i(u)
  = \widehat{D}_i(u)\,\widehat{K}_i^{-1}\widetilde{u},
  \label{eq:unproject}
\end{equation}
% Code: Pi3_train/care3r/models/care3r_model.py, Care3rModel._unproject.
where $\widetilde{u}$ is the homogeneous image coordinate. The corresponding global pointmap is
\begin{equation}
  \widehat{P}^{g}_i(u)
  = \left[
      \widehat{T}_i
      \begin{bmatrix}\widehat{P}^{\ell}_i(u) \\ 1\end{bmatrix}
    \right]_{1:3}.
  \label{eq:global-points}
\end{equation}
% Code: Pi3_train/care3r/models/care3r_model.py, Care3rModel.forward (points).
A learned scale query cross-attends to the output register and dense patch tokens. A scalar log-scale is produced for each frame, averaged across the sequence, and exponentiated to give one positive metric scale $\widehat{s}$ per sequence. Accordingly, the metric local pointmap and depth used at inference are
\begin{equation}
  \widehat{P}^{\ell,m}_i(u)=\widehat{s}\,\widehat{P}^{\ell}_i(u),
  \qquad
  \widehat{D}^{m}_i(u)=\widehat{s}\,\widehat{D}_i(u).
  \label{eq:metric-output}
\end{equation}
% Code: Pi3_train/care3r/models/care3r_model.py, Care3rModel.forward (scale), and
% Pi3_eval/eval_contact_region.py, model_metric_depth_window.
A separate EoMT-style query head predicts instrument mask and class logits from the dense patch tokens.

In one pass the model returns local and global pointmaps, camera poses, metric scale, instrument segmentation, and confidence. Contact is read directly from the reconstructed geometry of the tip and surrounding tissue. The benchmark supplies shared tip and mask annotations to isolate geometry from localization. The predicted segmentation remains available for downstream applications.

\paragraph{Base objective.}
Applying REL and NORM to Equation~\ref{eq:main-base-loss} gives
\begin{equation}
  \mathcal{L}_{\mathrm{base}}^{\mathrm{REL,NORM}}
  = \mathcal{L}_{\mathrm{point}}^{\mathrm{REL,NORM}}
  + 0.1\,\mathcal{L}_{\mathrm{cam}}
  + \lambda_{\mathrm{seg}}\mathcal{L}_{\mathrm{seg}}.
  \label{eq:base-loss}
\end{equation}
% Code: Pi3_train/care3r/models/loss.py, Care3rLoss.forward.
Here $\Delta_{\mathrm{point}}=\mathcal{L}_{\mathrm{point}}^{\mathrm{REL,NORM}}-\mathcal{L}_{\mathrm{point}}$. The component losses are
\begin{align}
  \mathcal{L}_{\mathrm{point}}^{\mathrm{REL,NORM}}
    &=\mathcal{L}_{\mathrm{aleatoric}}^{\mathrm{REL,trim}}
      +\lambda_{\mathrm{normal}}\mathcal{L}_{\mathrm{normal}}+0.1\mathcal{L}_{\mathrm{scale}}, \\
  \mathcal{L}_{\mathrm{cam}}
    &=100\mathcal{L}_{\mathrm{trans}}+\mathcal{L}_{\mathrm{rot}}, \\
  \mathcal{L}_{\mathrm{seg}}
    &=\mathcal{L}_{\mathrm{mask}}+\mathcal{L}_{\mathrm{Dice}}
      +\mathcal{L}_{\mathrm{class}}.
  \label{eq:base-components}
\end{align}
% Code: Pi3_train/care3r/models/loss.py, PointLoss.forward and CameraLoss.forward;
% Pi3_train/care3r/models/mask_classification_loss.py, MaskClassificationLoss.forward.
Here $\lambda_{\mathrm{seg}}=1$ and $\lambda_{\mathrm{normal}}=20$ in the reported configuration. For a valid pixel with inverse-depth-weighted point error $e$ and predicted confidence $c\in[1,10^3]$, the aleatoric point term is $c e-\alpha\log c$ with $\alpha=0.02$, the confidence-aware form of DUSt3R~\citep{wang2024dust3r}. $\mathcal{L}_{\mathrm{normal}}$ compares predicted and ground-truth local surface normals, $\mathcal{L}_{\mathrm{scale}}$ is an $L_1$ loss between predicted and target log-scales, and the camera terms use Huber translation error over all ordered frame pairs and rotation-angle error. Segmentation follows Mask2Former~\citep{cheng2022mask2former}: queries are assigned to ground-truth masks by Hungarian matching before the mask, Dice, and class terms are evaluated. The contact objective is detailed in Appendix~\ref{app:loss-details}.
% Code: Pi3_train/care3r/models/loss.py, PointLoss.forward and CameraLoss.forward;
% Pi3_train/care3r/models/mask_classification_loss.py, MaskClassificationLoss.forward;
% Pi3_train/train_contact_v2.sh and configs/px_e1_oldsplit_ft.yaml (weights and trimming).

\paragraph{Trimmed point regression.}
On Hamlyn, StereoMIS, and \esdcontact{}, whose depth is derived from stereo, the point loss retains the $90\%$ of valid pixels with the smallest confidence-free point errors, keeps ties, and renormalizes by the number retained. The normal term uses its own valid neighborhoods without trimming, so a high retention keeps the depth and normal supervision on nearly the same pixels.
% Code: Pi3_train/care3r/models/loss.py, PointLoss.forward.

\subsection{\esdcontact{} Dataset Details}
\label{app:esd-contact}

\paragraph{Acquisition.}
All clips were recorded during ex-vivo ESD on porcine stomachs purchased from a local food market. No live animals were involved. Thirteen clips use a stereo endoscope ($1280\times720$ per view, stored in portrait orientation, i.e.\ 1280 pixels high), and one clip uses a different, monocular endoscope ($992\times992$). A side-view camera ($1920\times1080$, landscape), calibrated with a checkerboard and placed roughly orthogonal to the endoscope axis, is temporally synchronized with the primary views. On the three clips of the last session, an LCR sensor records the knife--tissue electrical resistance, which falls from the megaohm range during hover to tens of kilohms during contact. We retained 8,241 of 50,193 recorded frames (16.4\%) after filtering for image quality, redundancy, and visibility. The retained fraction ranged from 7\% to 44\% across clips.

\paragraph{Annotation.}
Annotators label sparse frames of each clip. In the primary view they draw semantic masks (knife, forceps, and lesion) and mark the knife tip and tissue landmarks; in the side view they mark the knife tip, three shaft points, and the same tissue landmarks. Masks are propagated through the video with SAM2~\citep{ravi2025sam2} and keypoints with CoTracker2~\citep{karaev2024cotracker}, and all propagated labels are manually reviewed. Gaps of at most 15 frames in the primary-view tip track are filled by linear interpolation and flagged. Each frame carries one of four interaction states, judged on the side view: hover, near, contact, or unknown, where unknown mostly marks contacts whose tip is occluded. On the three sensor clips, an automatic procedure first derives the states from the resistance trace and an annotator then verifies every frame; residual mucus can bridge the electrodes after the tip lifts off, so the raw trace can over-report contact, and such frames are corrected during verification. On the other clips, the states are annotated manually. Near and unknown frames are excluded from contact and hover supervision and from classification. We retain near frames for continuous gap analysis.

\paragraph{Depth.}
FoundationStereo~\citep{wen2025foundationstereo} estimates depth from rectified stereo pairs. We store depths up to 100\,mm and use them to supervise depth and normals during training and as a stereo reference during evaluation. Estimates can be noisy on distant or weakly textured tissue. The monocular clip has no stereo reference.

\paragraph{Statistics and split.}
Table~\ref{tab:esd-clips} lists the clips. The four validation clips (Clips 001, 005, and 012, plus the monocular Clip 011) are excluded from training. Of their 2,856 frames, 26 are unknown and 21 are near, leaving 845 contact and 1,964 hover frames. The stereo clips contribute 457 contact and 1,662 hover frames, and the monocular clip contributes 388 and 302. The other ten clips (5,385 frames) supply training data. Clips from a common session cover different tissue regions. Two training clips (Clip 007 and Clip 009) show a worn knife tip and retain dense and profile supervision. We exclude them from contact and hover supervision because their tip annotations are unreliable.
% Source: Datasets/ESD_all/ESD_stereo/README.md (per-clip counts; near = frames - hover - contact - unknown);
% Results_from_h20/SUMMARY_all.md Section 2.3 (scored frames); train_contact_v2.sh CONTACT_EXCL.

\begin{table}[t]
  \centering
  \caption{\textbf{\esdcontact{} clips} by clip ID. We exclude near and unknown frames from interaction supervision and classification, retaining near frames for gap correlation and timelines. LCR marks resistance recordings. $^\dagger$A worn knife tip precludes contact supervision.}
  \label{tab:esd-clips}
  \small
  \begin{tabular}{l rrrrr ccl}
    \toprule
    Clip & Frames & Hover & Contact & Near & Unknown & Endoscope & LCR & Split \\
    \midrule
    Clip 001 & 645 & 516 & 115 & 14 & 0 & stereo & & validation \\
    Clip 002 & 306 & 172 & 121 & 7 & 6 & stereo & & training \\
    Clip 003 & 177 & 27 & 146 & 4 & 0 & stereo & & training \\
    Clip 004 & 572 & 361 & 205 & 6 & 0 & stereo & & training \\
    Clip 005 & 718 & 577 & 130 & 7 & 4 & stereo & & validation \\
    Clip 006 & 186 & 96 & 87 & 3 & 0 & stereo & & training \\
    Clip 007$^\dagger$ & 399 & 188 & 117 & 0 & 94 & stereo & & training \\
    Clip 008 & 709 & 419 & 290 & 0 & 0 & stereo & & training \\
    Clip 009$^\dagger$ & 598 & 479 & 114 & 0 & 5 & stereo & & training \\
    Clip 010 & 885 & 677 & 208 & 0 & 0 & stereo & & training \\
    Clip 011 & 712 & 302 & 388 & 0 & 22 & monocular & & validation \\
    Clip 012 & 781 & 569 & 212 & 0 & 0 & stereo & \checkmark & validation \\
    Clip 013 & 1,062 & 811 & 251 & 0 & 0 & stereo & \checkmark & training \\
    Clip 014 & 491 & 184 & 307 & 0 & 0 & stereo & \checkmark & training \\
    \midrule
    Total & 8,241 & 5,378 & 2,691 & 41 & 131 & & & \\
    \bottomrule
  \end{tabular}
\end{table}

\paragraph{Side-view distances.}
Side-view relative depth from Depth Anything~3~\citep{lin2025depthanything3} is undistorted and scaled with the known 9.20\,mm distance between two marked shaft points, and distances are rejected when the reconstructed tip is inconsistent with the shaft points. For a hover frame, matched tip and tissue observations then provide one point-to-point distance per valid tissue anchor $j$, computed with the calibrated side-view back-projection $X_i^s$ as
\begin{equation}
  d_{ij}^{\mathrm{side}}
    =\|X_i^s(v_i^{\mathrm{tip}})-X_i^s(v_{ij}^s)\|_2.
  \label{eq:side-distance}
\end{equation}
For a contact frame, the discrete state supplies the zero-clearance target. Figure~\ref{fig:triangle} shows how these measurements interact with the primary view. The triangle target never samples primary-view tip depth; it uses the primary-view tip ray, the stereo-derived tissue geometry, and the side-view distance. All side-view processing is performed offline, the resulting targets stay fixed during training, and inference requires no auxiliary camera.
% Code: Pi3_train/datasets/esd_stereo_dataset.py, _load_contact_gt, _load_dperp,
% and _get_views; side-view scaling and the tip--shaft check in
% Depth-Anything-3/src/precompute_contact_gt.py (--tip_shaft_max).

\subsection{Local Surface Estimation}
\label{app:local-plane}

A pointmap provides 3D samples but no explicit topology or signed distance field. The contact loss constructs an oriented local surface around the annotated instrument-tip pixel $u_i^{\mathrm{tip}}$. It uses two rings, each with 16 uniformly spaced samples. For $r\in\{0.03,0.08\}$ and $k\in\{0,\ldots,15\}$, their image coordinates are
\begin{equation}
  u_{irk}=u_i^{\mathrm{tip}}
  +r\min(H,W)
  \begin{bmatrix}
    \cos(2\pi k/16) & \sin(2\pi k/16)
  \end{bmatrix}^{\!\top}.
  \label{eq:ring}
\end{equation}
% Code: Pi3_train/care3r/models/loss.py, ContactPlaneLoss.__init__ and _ring_points.
Let $M_i^{\mathrm{inst}}$ be the ground-truth instrument mask and let $\mathcal{B}(X,u)$ denote bilinear sampling. The binary sampling weight is
\begin{equation}
  w_{irk}
  = \mathbf{1}[u_{irk}\ \text{is in bounds}]
    \mathbf{1}[\mathcal{B}(M_i^{\mathrm{inst}},u_{irk})<10^{-3}],
  \label{eq:ring-validity}
\end{equation}
% Code: Pi3_train/care3r/models/loss.py, ContactPlaneLoss._ring_points.
so a location is rejected even when only its bilinear interpolation neighborhood touches the instrument. The same bilinear kernel and coordinate convention are used to sample the pointmap.

Let $q_{irk}=\operatorname{sg}[\operatorname{nan2num}(\mathcal{B}(\widehat{P}^{\ell}_i,u_{irk}))]$, where $\operatorname{sg}$ is stop-gradient, and flatten $(r,k)$ to a single sample index $a$. With $S_i=\max(\sum_a w_{ia},10^{-8})$, we fit the plane by
\begin{align}
  c_i &= \frac{\sum_a w_{ia}q_{ia}}{S_i}, \\
  \Sigma_i &= \frac{\sum_a w_{ia}(q_{ia}-c_i)(q_{ia}-c_i)^{\top}}{S_i}
              +10^{-8}I_3, \\
  n_i &= \operatorname{eigmin}(\Sigma_i),
  \label{eq:plane-fit}
\end{align}
% Code: Pi3_train/care3r/models/loss.py, ContactPlaneLoss._fit_plane and forward.
We refine the plane once using absolute point-to-plane residuals. For the median calculation, invalid samples receive a residual one unit above the maximum. We discard valid samples with residuals greater than three times this median, reverting to the initial weights if fewer than six samples remain. We require at least six tissue samples and $\sqrt{\lambda_{i,2}}>10^{-4}$, where $\lambda_{i,2}$ is the second-smallest covariance eigenvalue. We orient the normal towards the camera so that $n_{i,z}\leq0$. Bilinear sampling at the tip gives $p_i^{\mathrm{tip}}=\mathcal{B}(\widehat{P}^{\ell}_i,u_i^{\mathrm{tip}})$, and the predicted signed clearance is
\begin{equation}
  \widehat{d}^{\perp}_i
  = (p_i^{\mathrm{tip}}-c_i)^{\top}n_i.
  \label{eq:pred-clearance}
\end{equation}
% Code: Pi3_train/care3r/models/loss.py, ContactPlaneLoss.forward (signed).
With this orientation, positive values place the tip on the camera-facing side of the surface, zero denotes contact with the fitted plane, and negative values indicate penetration or an ordering error.

\subsection{Triangle Construction and Geometric Constraints}
\label{app:triangle}

The side view provides an estimate of a point-to-point distance, whereas Equation~\ref{eq:pred-clearance} is a point-to-plane distance. Regressing one quantity onto the other introduces a slope- and anchor-dependent bias. \tccas{} removes this mismatch by converting the side-view measurement into a perpendicular clearance target before training.

Figure~\ref{fig:triangle} illustrates the construction, which is computed offline. Let $A_i$ be the unknown 3D tip in the primary camera frame. The annotated tip pixel defines the unit ray
\begin{equation}
  \hat{\mathbf r}_i=\frac{K^{-1}\widetilde{u}_i^{\mathrm{tip}}}
            {\|K^{-1}\widetilde{u}_i^{\mathrm{tip}}\|_2},
  \label{eq:tip-ray}
\end{equation}
% Code: .claude/_precompute_dperp.py, construction of the unit ray from tip and FX/FY/CX/CY.
which does not require tip depth. An offline reference plane $\Pi_i^{\star}=(c_i^{\star},n_i^{\star})$ is fitted by SVD to positive FoundationStereo depth samples on the two-ring pattern in Equation~\ref{eq:ring}, after applying the same bilinear instrument-mask rejection and requiring at least six samples. The ray--plane intersection is
\begin{equation}
  B_i = \frac{(c_i^{\star})^{\top}n_i^{\star}}
             {\hat{\mathbf r}_i^{\top}n_i^{\star}}\,\hat{\mathbf r}_i.
  \label{eq:ray-plane}
\end{equation}
% Code: .claude/_precompute_dperp.py, lines computing c, n, rn, and B.
For a valid annotated tissue anchor $j$, the same FoundationStereo map gives $C_{ij}$ by bilinear depth sampling and unprojection. Let $L_{ij}=|B_iC_{ij}|$ and let $H_{ij}$ be the perpendicular foot of $A_i$ on $\Pi_i^{\star}$. The angle at $B_i$ is $\theta_{ij}=\angle A_iB_iC_{ij}$, encoded as
\begin{equation}
  \cos\theta_{ij}
  = \frac{(-\hat{\mathbf r}_i)^{\top}(C_{ij}-B_i)}{L_{ij}}.
  \label{eq:triangle-angle}
\end{equation}
% Code: .claude/_precompute_dperp.py, computations of BC, L, and cosB.
The side view supplies $d^{\mathrm{side}}_{ij}=|A_iC_{ij}|$ (Equation~\ref{eq:side-distance}). We place $A_i$ on the camera-facing half of the tip ray through $B_i$ and keep the larger root of the quadratic implied by the law of cosines:
\begin{equation}
  s_{ij} \equiv |A_iB_i|
  = L_{ij}\cos\theta_{ij}
  + \sqrt{(d^{\mathrm{side}}_{ij})^2
    - L_{ij}^2(1-\cos^2\theta_{ij})}.
  \label{eq:triangle-solve}
\end{equation}
% Code: .claude/_precompute_dperp.py, computations of disc and AB.
Two positive roots exist when the discriminant is positive, $d^{\mathrm{side}}_{ij}<L_{ij}$ and $\cos\theta_{ij}>0$. Both solutions place the tip on the camera-facing side of the plane. Across the 13 stereo clips, this ambiguity occurs for about 38\% of accepted hover anchors and 45\% of valid nearest hover anchors. The median ratio of the smaller to the larger root is 0.40. Choosing the larger root gives the greater of the two feasible clearances.
Projecting this displacement onto the plane normal gives the target
\begin{equation}
  d^{\perp}_{ij}=s_{ij}\,|\hat{\mathbf r}_i^{\top}n_i^{\star}|
                  =|A_iH_{ij}|.
  \label{eq:triangle-target}
\end{equation}
% Code: .claude/_precompute_dperp.py, computation of dp.
An anchor is accepted only if its side-view label and tissue depth are valid and
\begin{equation}
  \Delta_{ij}=(d^{\mathrm{side}}_{ij})^2
      -L_{ij}^2(1-\cos^2\theta_{ij})>0,
  \quad s_{ij}>0,
  \quad L_{ij}\geq10^{-6},
  \quad |\hat{\mathbf r}_i^{\top}n_i^{\star}|\geq10^{-6}.
  \label{eq:triangle-valid}
\end{equation}
% Code: .claude/_precompute_dperp.py, all continue conditions in the anchor loop.
For each hover frame we fix $j_i$ to the annotated tissue landmark closest to the tip in the side view. If this anchor violates a geometric constraint, the frame contributes no hover loss.
% Code: Pi3_train/datasets/esd_stereo_dataset.py, ESDStereoDataset._get_views;
% Pi3_train/care3r/models/loss.py, ContactPlaneLoss.forward (nearest/gather/tvalid).
% The diagnostic d_perp_frame weighted median written by _precompute_dperp.py is not loaded.

The anchor $C_{ij}$ need not lie on $\Pi_i^{\star}$. Projecting onto the normal expresses the target in the same point-to-plane geometry as the prediction in Equation~\ref{eq:pred-clearance}.

\paragraph{Cross-view correspondence.}
The construction requires temporal synchronization and a shared landmark identity across views. The primary view fixes the tip ray, stereo depth determines the local plane and anchor position, and the calibrated side view supplies a scalar distance per anchor. The known distance between two shaft landmarks sets the scale of the side-view depth estimate (Equation~\ref{eq:side-distance}). These quantities suffice to compute clearance without estimating a relative camera pose between the endoscope and the side camera.

\subsection{Loss Normalization and State Masks}
\label{app:loss-details}

The point loss compares predictions to ground-truth points expressed in a unit scene coordinate system. For sequence $b$, we compute the millimetre normalization factor after transforming ground-truth points to the first-camera frame:
\begin{equation}
  \eta_b
  =\frac{\sum_{i,u}v_{bi}(u)\,\|P^{\mathrm{gt}}_{bi}(u)\|_2}
         {\sum_{i,u}v_{bi}(u)+10^{-8}},
  \label{eq:scene-normalization}
\end{equation}
% Code: Pi3_train/care3r/models/loss.py, Care3rLoss.prepare_gt (norm_factor).
where $v_{bi}$ is the valid-depth mask. The selected triangle target is converted to pointmap units as $t_i=d^{\perp}_{i j_i}/\eta_b$, without further scaling.
% Code: Pi3_train/datasets/esd_stereo_dataset.py (hover_target='d_perp');
% Pi3_train/care3r/models/loss.py, Care3rLoss.prepare_gt (d_side_unit) and
% ContactPlaneLoss.forward (hover_gain=1.0 and nearest-index gather).

We aggregate the losses with the masked mean
\begin{equation}
  \operatorname{WM}(x,m)
  =\frac{M^{-1}\sum_{i=1}^{M}m_i x_i}
         {M^{-1}\sum_{i=1}^{M}m_i+10^{-7}},
  \label{eq:weighted-mean}
\end{equation}
% Code: Pi3_train/care3r/models/loss.py, weighted_mean.
where $M$ is the number of frames in the batch. An empty mask contributes zero. Both masks require a valid tip and local plane. The mask $m_i^c$ selects contact frames and $m_i^h$ selects hover frames with a valid anchor $j_i\geq0$ and triangle target. For hover, we also check the stability of the local plane by scaling the ring radii by 0.95 and 1.05. We exclude a frame if a successful refit changes the detached tip-to-plane distance by more than $0.2|t_i|$. A failed refit leaves the mask unchanged. The hover term and FLOOR share this mask. Contact frames impose
\begin{equation}
  \mathcal{L}_{\mathrm{contact}}
  = \operatorname{WM}\!\left(
      \mathcal{H}_{\delta}(\widehat{d}^{\perp}),m^c\right),
  \label{eq:contact-loss}
\end{equation}
% Code: Pi3_train/care3r/models/loss.py, ContactPlaneLoss.forward (contact_per).
where $\mathcal{H}_{\delta}$ is the Huber loss with $\delta=0.1$; unlike the millimetre targets and tolerances, $\delta$ is set directly in pointmap units. For hover frames, we apply a relative dead band with $\epsilon_h=0.2$:
\begin{align}
  e_i &= \widehat{d}^{\perp}_i-t_i, \\
  \widetilde{e}_i
      &= \operatorname{sign}(e_i)
         \left[|e_i|-0.2|t_i|\right]_+, \\
  \mathcal{L}_{\mathrm{hover}}
      &= \operatorname{WM}\!\left(
           \mathcal{H}_{\delta}(\widetilde{e}),m^h\right).
  \label{eq:hover-loss}
\end{align}
% Code: Pi3_train/care3r/models/loss.py, ContactPlaneLoss.forward (target, tvalid,
% resid, band, hover_per).
Near, unknown, occluded, and invalid frames contribute neither contact nor hover loss. The two-sided residual corrects both under- and over-separation and has zero gradient inside the tolerance band.

These are the contact and hover terms of Equation~\ref{eq:main-tccas-loss}. Expanding $\Delta_{\mathrm{geom}}$ in Equation~\ref{eq:main-total-loss} and using the adjusted base objective in Equation~\ref{eq:base-loss} gives
\begin{equation}
  \mathcal L=\mathcal L_{\mathrm{base}}^{\mathrm{REL,NORM}}
    +3\left(\mathcal L_{\mathrm{contact}}+\mathcal L_{\mathrm{hover}}
                    +\mathcal L_{\mathrm{floor}}\right)
    +0.3\mathcal L_{\mathrm{profile}}.
  \label{eq:total-loss}
\end{equation}
% Code: Pi3_train/care3r/models/loss.py, ContactPlaneLoss.forward and Care3rLoss.forward;
% Pi3_train/train_contact_v2.sh, CONTACT_W and MONOFS.
Because the plane samples in Equation~\ref{eq:plane-fit} are detached, the direct pointmap gradients of the contact, hover, and floor terms pass through $p_i^{\mathrm{tip}}$ and not the fitted tissue plane. The formulation adds no inference-time branch.

\subsection{Hover Floor, Blade Profile, and Loss Weights}
\label{app:v2-details}

\paragraph{Additive hover floor.}
The side-view target and primary stereo geometry can disagree, so every eligible hover frame retains its triangle-target term and also receives a one-sided clearance floor:
\begin{equation}
  \mathcal L_{\mathrm{floor}}
  =\operatorname{WM}\!\left(
    \mathcal{H}_{0.1}\!\left([\phi/\bar\eta_{b(i)}-\widehat d_i^{\perp}]_+\right),m^h\right),
  \qquad \phi=1.04\,\mathrm{mm},
  \label{eq:contact-v2-floor}
\end{equation}
where $\bar\eta_b=\max(\eta_b,10^{-6})$ is the clamped sequence normalization factor. We set $\phi=1.04$\,mm, the 90th percentile of contact distances on the training clips. The penalty and its gradient vanish above this floor.
% Code: Pi3_train/care3r/models/loss.py, ContactPlaneLoss.forward (floor_u, fl,
% floor_per, hover_w); train_contact_v2.sh, FLOOR.

\paragraph{Normal-weight calibration.}
On the training data, the per-pixel gradient of the unweighted normal loss was approximately $1/61$ of the depth gradient on tissue and $1/69$ on instruments. Weighting the normal term by 20 brings both ratios close to 0.3.
% Code: .claude/_blade/calibrate_normal_weight.py; train_contact_v2.sh, NORM.

\paragraph{REL and trimmed point regression.}
Let $V_i$ be the valid depth pixels in frame $i$, $N_i=|V_i|$, and $N_i^{\mathrm{inst}}$ their instrument-pixel count. The per-frame weight normalizer is
\begin{equation}
  w_i(u)=1+(\kappa-1)M_i^{\mathrm{inst}}(u),\qquad
  a_i=\max\!\left(1+(\kappa-1)\frac{N_i^{\mathrm{inst}}}{\max(N_i,1)},10^{-3}\right),
  \quad \kappa=0.
  \label{eq:contact-v2-rel}
\end{equation}
% Code: Pi3_train/care3r/models/loss.py, PointLoss.forward (n_valid, n_instr, mean_w).
Let $h_i(u)$ mark pixels retained by confidence-free error trimming and $k_i=\sum_{u\in V_i}h_i(u)$. On the trimmed datasets, the cutoff is the $\lceil0.9N_i\rceil$-th smallest error among valid pixels, with ties retained; frames outside this list retain all valid pixels. Writing $\ell_i(u)=\widehat C_i(u)\,\varepsilon_i(u)-0.02\log \widehat C_i(u)$ for the confidence-weighted error, with $\varepsilon_i(u)$ the inverse-depth-weighted point error averaged over its three coordinates, the loss over valid pixels is
\begin{equation}
  \mathcal L_{\mathrm{aleatoric}}^{\mathrm{REL,trim}}
  =\frac{\displaystyle\sum_i\sum_{u\in V_i}
       \frac{w_i(u)}{a_i}\,
       \frac{N_i h_i(u)}{\max(k_i,1)}\,\ell_i(u)}
      {\displaystyle\sum_i N_i}.
  \label{eq:contact-v2-reduction}
\end{equation}
% Code: Pi3_train/care3r/models/loss.py, PointLoss.forward (w_instr, w_trim,
% local_pts_loss.mean). Empty valid batches use a graph-connected zero.
The normalizer is computed before trimming; the final mean is over all valid pixels in the batch, not an unweighted mean of frames. Empty valid batches contribute zero. The $10^{-3}$ clamp handles all-instrument frames. Normal supervision retains its separate depth-edge and neighborhood masks, so removing instrument pixels from this regression term does not remove their normal supervision.

\paragraph{Profile term.}
The knife mask comes from the semantic annotation and is augmented together with the image and the other masks. The principal axis of the knife pixels, oriented towards the annotated tip, is partitioned into $K=48$ bins that become denser towards the tip. For bin $k$ of frame $i$, $\bar z_{ik}$ is the mean predicted camera depth of its knife pixels and $\bar z^{\mathrm{FS}}_{ik}$ the mean FS depth of the same pixels; knife pixels without valid FS depth are left out of the FS mean but still define the bins, so both profiles are binned alike. The first 80\% of the bins form the shaft and the remaining bins the tip. With $\bar z_i^{\mathrm{shaft}}$ and $\bar z_i^{\mathrm{FS,shaft}}$ the means over the shaft bins valid in both profiles,
\begin{align}
  \mathcal L_{\mathrm{profile}}
  &=\operatorname{WM}_{i,k}\!\left(\bigl[\,|\delta_{ik}|-\epsilon_{\mathrm p}/\bar\eta_{b(i)}\,\bigr]_+,\ \nu_{ik}\right),
  \qquad \epsilon_{\mathrm p}=0.2\,\mathrm{mm}, \nonumber\\
  \delta_{ik}
  &=(\bar z^{\mathrm{FS}}_{ik}-\bar z_i^{\mathrm{FS,shaft}})-(\bar z_{ik}-\bar z_i^{\mathrm{shaft}}),
  \label{eq:profile-loss}
\end{align}
% Code: Pi3_train/care3r/models/loss.py, BladeMonotonicLoss.forward (ref='fs': gm, zg_b,
% shaft centring sh/sw, scored, two_sided); Care3rLoss (blade_mono_bins=48, dense_tip).
where $\nu_{ik}$ marks tip bins valid in both profiles, in frames with at least 400 knife pixels and at least five valid shaft bins; a bin is valid when it holds at least 15 knife pixels. The FS profile is detached, since it is data rather than a quantity to optimize, and gradients reach the prediction only through the per-bin means, so each correction is shared by all pixels of a bin. Because each profile is centred on its own shaft, a constant depth offset of the instrument leaves the term unchanged: it constrains shape and leaves placement to the contact and hover terms. The term applies to every \esdcontact{} training frame with enough knife pixels, whatever its interaction state. FLOOR and the profile term convert their millimetre values with $\bar\eta_b$.

\paragraph{Exclusions and ablation settings.}
Contact and hover supervision is disabled on Clip 007 and Clip 009, whose worn knife tips make the tip annotations unreliable, by invalidating their tip and state fields; their dense supervision and the profile term remain, and without a valid tip the profile term orients the knife axis towards the upper-left image corner. In the ablations, removing NORM restores the normal weight to one while normal supervision on \esdcontact{} stays enabled, and removing REL restores $\kappa=1$.
% Code: Pi3_train/train_contact_v2.sh (CONTACT_EXCL, case arms);
% esd_stereo_dataset.py (_contact_excluded); Care3rLoss.forward (blade_mono_loss).

\subsection{Contact Measurement and Evaluation}
\label{app:benchmark}

We score geometry against the annotated interaction state. For \method{}, we multiply the local pointmap by $\widehat s$, take its camera-axis $z$ coordinate, and bilinearly resize to native image resolution. We likewise resize each baseline's depth. Let $\widehat D_i^m$ denote the resulting map after the scale adjustment described below. We define the signed axial gap as
\begin{equation}
  g_i = \underbrace{\operatorname{med}_{u\in\mathcal{R}_i}\widehat D_i^m(u)}_{Z_i^{\mathrm{ring}}}
      - \underbrace{\operatorname{med}_{u\in\mathcal{T}_i}\widehat D_i^m(u)}_{Z_i^{\mathrm{tip}}}.
  \label{eq:tip-ring-gap}
\end{equation}
% Source: tools/readout_B.py (calc), Pi3_eval/eval_contact_region.py (upsample_to).
Both regions are centred at the annotated tip rounded to the nearest pixel. We retain finite depth values above 0.1 in the map's units. The tip set $\mathcal T_i$ contains valid instrument pixels in a $7\times7$ box. If fewer than three remain, we use all valid pixels in the box, still requiring three. This fallback occurs in 209 of 2,830 frames for each model. The tissue set $\mathcal R_i$ contains valid pixels at Euclidean radii from $0.03\min(H,W)$ to $0.05\min(H,W)$ inclusive. We exclude both instruments (labels 1 and 2) and ignored pixels (10) and require at least five tissue samples. The fixed annulus reduces reliance on the exact contour but still depends on the mask and tip. We retain negative gaps. A tip in front of the surrounding tissue generally gives $g_i>0$. Tissue slope, occlusion and background visible across an edge can all change $g_i$. This axial statistic differs from the perpendicular training distance in Equation~\ref{eq:pred-clearance}, which uses a fitted plane.

\paragraph{Scale alignment and operating points.}
On each stereo frame we multiply the prediction by the ratio of the FS median to the predicted median over the same tissue pixels. These exclude instruments and ignored labels, require both depths above 0.1 and must number at least 30. We apply this rule to every method. The monocular clip retains its native scale. We apply Equation~\ref{eq:tip-ring-gap} directly to FS as a stereo reference. Its median contact gap is $+0.156$\,mm. Contact is the positive class for both ROC--AUC and AP, with score $-g_i$. Appendix~\ref{app:contact-thresholds} details the operating points and aggregation, and Table~\ref{tab:window} examines the effect of alignment.
% Code: Pi3_eval/eval_contact_region.py, tissue_median_scale (--median_align_fs).

We also report the contact--hover separation
\begin{equation}
  \Delta
  = \operatorname{med}(g_i\mid s_i=\mathrm{hover})
  - \operatorname{med}(g_i\mid s_i=\mathrm{contact}),
  \label{eq:sep}
\end{equation}
pooled over the 2,115 stereo classification frames with valid gaps for every method and FS (Figure~\ref{fig:distributions}). FS also supplies tissue geometry for training and scale for evaluation. Its gaps provide a reference for comparison, while the annotated states provide evidence for contact discrimination. A larger $\Delta$ alone does not establish more accurate clearance.
\paragraph{Blade profile consistency.}
A clearance loss could in principle be satisfied by bending the tip towards the camera, which would also enlarge the hover gap read by the benchmark. We therefore compare the predicted blade profile with FS. Along the tip-oriented principal axis of the knife mask, the evaluator takes the median depth in 30 bins at native image resolution and reads the tip dip
\begin{equation}
  \operatorname{dip}_i
  =\min_{k\in\{24,\ldots,29\}}z^{\mathrm{med}}_{ik}
   -\max_{k\in\{0,\ldots,23\}}z^{\mathrm{med}}_{ik},
  \label{eq:blade-dip}
\end{equation}
% Code: Pi3_eval/eval_blade_geometry.py, blade_profile and tip_dip
% (nbin=30, min_px=15, tail=0.20; ignore NaN bins).
which is negative when the tip is closer to the camera than the shaft. We use the tip-associated connected component of the knife mask and require at least 400 knife pixels, 20 pixels of projected extent, and 15 pixels per bin. We use the native metric depths from the blade-profile evaluation without FS alignment, independently of the annular readout. On hover frames of Clip 001, Clip 005 and Clip 012, median dip for \method{} exceeds FS on all three clips (1.24, 1.43 and 1.31\,mm versus 1.13, 0.93 and 0.83\,mm). On Clip 001, however, 25 of 516 hover frames have a dip below $-1$\,mm, compared with 1.0\% for FS and none for the variant without contact and hover supervision. The fifth percentile is $-0.98$\,mm for \method{} and $+0.61$\,mm for FS. Changing the ranking of these 25 hover frames could affect at most $25/516$ of the contact--hover pairs on Clip 001. This upper bound exceeds the observed AUC gain of 0.0206.
% Code: Pi3_eval/eval_blade_geometry.py, aggregate; blade_mask for the component selection.
% Numbers: Pi3_eval/outputs/ctv2_{main_fs_fix,noct_fs}/geometry/*_b2.json (fs_dip_* fields give FS).

\section{Experimental Setup and Evaluation Protocols}
\label{app:experimental-setup}

\subsection{Training Datasets and Supervision}
\label{app:training-data}

The twelve datasets in Table~\ref{tab:training-data} provide complementary supervision for geometry, camera motion, and instrument segmentation. Depth supervision comes from rendering, registration, and stereo estimation.
% Code: Pi3_train/configs/baseline.yaml and px_e1_oldsplit_ft.yaml,
% train_dataset.weights;
% Pi3_train/datasets/*_dataset.py; datasets/__init__.py defines loss eligibility.
% Citations verified 2026-09-26 (publisher/arXiv pages); PolypVirtual is the virtual subset of
% PolypSense3D (Pi3_train/datasets/polypvirtual_dataset.py data_root); ESDSEG is in-house.

\begin{table}[t]
  \centering
  \caption{\textbf{Training mixture.} The second column lists available annotations. The last column gives relative sampling weights.}
  \label{tab:training-data}
  \small
  \begin{tabular}{>{\raggedright\arraybackslash}p{0.30\linewidth} >{\raggedright\arraybackslash}p{0.52\linewidth} r}
    \toprule
    Dataset & Reference information & Weight \\
    \midrule
    C3VD~\citep{bobrow2023c3vd} & Registered phantom depth and camera poses & 10,000 \\
    C3VDv2~\citep{golhar2026c3vdv2} & Phantom depth and camera poses & 10,000 \\
    SimCol~\citep{rau2023simcol3d} & Synthetic depth and camera poses & 8,000 \\
    SCARED~\citep{allan2021scared} & Structured-light depth and camera poses & 8,000 \\
    StereoMIS~\citep{hayoz2023pose} & Camera poses; FoundationStereo stereo depth & 8,000 \\
    Hamlyn~\citep{mountney2010three,recasens2021endodepthmotion} & FoundationStereo stereo depth & 10,000 \\
    PolypVirtual~\citep{liu2025polypsense3d} & Synthetic depth from the virtual subset (recorded poses are inconsistent and unused) & 6,000 \\
    EndoSynth~\citep{toussaint2025endosynth} & Depth and instrument masks; replicated single images & 5,000 \\
    EndoVis18~\citep{allan2020endovis18} & Instrument segmentation annotations & 5,000 \\
    ESDSEG & In-house instrument segmentation annotations & 10,000 \\
    KidneyDepth~\citep{olivamaza2025kidneydepth} & Synthetic depth; trajectory metadata & 5,000 \\
    \esdcontact{} & FoundationStereo stereo depth, masks, tips, states, side-view targets & 8,000 \\
    \bottomrule
  \end{tabular}
\end{table}

\paragraph{Training schedule.}
We initialize the model from the first public 1B checkpoint of VGGT-$\Omega$. We freeze the patch encoder, camera and register tokens, and the first 12 aggregator levels, leaving 621.3\,M trainable parameters. Each sample contains 1 to 12 views with 100,000 to 255,000 pixels per view and aspect ratios between 0.5 and 2.

We first train geometry, pose, and segmentation on the eleven datasets other than \esdcontact{} for 40,000 iterations. Stage~1 adds the \esdcontact{} training clips with FS depth supervision for 20,000 iterations, retaining the base supervision. The one-cycle schedule uses a 5\% warm-up and peak learning rates of $2\times10^{-5}$ for the heads and $2\times10^{-6}$ for the encoder. Stage~2 starts from the final stage-1 checkpoint and introduces \cas{}, REL, FLOOR, and NORM for 20,000 iterations, with peak learning rates of $10^{-5}$ and $10^{-6}$, respectively. Both stages use seed 1111 and four NVIDIA H20 GPUs. We evaluate the final checkpoint of each run.

\paragraph{Supervision variants.}
The FS profile control omits the contact, hover, and floor terms in stage~2. The line-profile variant in Table~\ref{tab:components} also differs in pose supervision. The other variants convert SimCol translations from centimetres and exclude inconsistent PolypVirtual poses and identity placeholders for Hamlyn and \esdcontact{} from the camera loss. In a comparison of the full model with and without these pose changes, the mean AUC differs by 0.0013 and the largest per-clip difference is 0.0037.
% Sources: Results_from_h20/h20_results_export/05_train/{ctv2_s1,ctv2_main}/hydra/config.yaml
% (the H20 resolved configs: stage 1 peak lr 2e-5 / 2e-6, stage 2 1e-5 / 1e-6, 20 x 1000 per stage,
% seed 1111, 4 GPUs per run, stage 1 from px_b2_base; resolution, views and freezing from
% Pi3_train/configs/{stage_h20,base_h20}.yaml); ctv2_h20_rerun_plan.html.

\subsection{Baselines and Comparison Settings}
\label{app:baselines}

\paragraph{Geometry baselines.}
We evaluate the released checkpoints of Pi3, DAv3 (DA3-LARGE-1.1), VGGT-$\Omega$ (1B), VGGT (1B), Fast3R, DUSt3R with global alignment, and Endo3R. We use the first public VGGT-$\Omega$ 1B checkpoint, which also initializes \method{}. Fast3R samples image-index embeddings at inference, so we use a single set of predictions across its contact metrics.

\paragraph{Segmentation baselines.}
We fine-tune SAM2.1 Hiera-Tiny~\citep{ravi2025sam2} and MambaVision-T~\citep{hatamizadeh2025mambavision} on the same split with a 10:5:5:8 dataset mixture. SAM2.1 processes up to eight causal RGB frames without prompts. MambaVision-T uses an ImageNet-1K backbone with a UPerNet decoder~\citep{xiao2018upernet} and predicts a binary mask from one $512\times512$ frame. After choosing the training duration on a development subset of the training split, we fit MambaVision-T on the full training split for three epochs (774 steps). SAM2.1 uses two epochs (390 steps).

\paragraph{Domain adaptation.}
For DAv3 (FT), we optimize the depth and confidence head and camera decoder of DA3-LARGE-1.1 (41.1\,M of 410.9\,M parameters). We freeze the backbone, camera encoder, and ray branches. Training uses the geometry splits and pose losses of \method{}, FS depth on \esdcontact{}, and the base normal loss. We omit segmentation-only datasets, instrument-specific losses, REL, and the increased normal weight. We evaluate the final checkpoint after 16,000 optimizer steps (20 epochs of 800 steps, seed 42).

For both \method{} and DAv3 (FT), C3VD and SCARED contribute training sequences distinct from the evaluation sequences. SERV-CT is unseen during training. The pretraining data of the external models may overlap with these benchmarks.

\paragraph{Contact evaluation.}
All nine models take monocular RGB sequences as input. The evaluator uses the same annotated tip and instrument mask for every model. The contact metrics and close-ups use the same depth predictions. Fast3R, DUSt3R, and Endo3R use landscape inputs (Table~\ref{tab:runtime}). For the stereo clips we align scale independently in each frame. Since frame-dependent scaling can affect the ranking of gaps, we also report native-scale results in Table~\ref{tab:window}.

% Source: Results_from_h20/SUMMARY_all.md Sections 2, 4, and 8;
% Results_local/external_baselines/<arm>/PROVENANCE.json.

\subsection{Contact Operating Points and Aggregation}
\label{app:contact-thresholds}

For the four validation clips together (845 contact, 1,964 hover), and for the monocular clip alone (388 contact, 302 hover), we predict contact when $g_i/Z_i^{\mathrm{ring}}\leq0.01$. For the stereo subset (457 contact, 1,662 hover) the rule is $g_i\leq0.5$\,mm. We use unrounded values and pool confusion counts within each scope. Balanced accuracy averages contact and hover recall. AUC and AP use $-g_i$ within each clip and give clips equal weight. Every model yields a gap on all 2,809 classification frames. FS lacks four hover readings on Clip 001, giving 2,115 common stereo classification frames. For Spearman $\rho$ we include 21 near frames, compute the correlation of model and FS gaps within each stereo clip over jointly valid frames (2,136 in total), and average the three coefficients.
% Source: stats/all.csv and stats/table1.csv (metrics_b.py).

\subsection{Task-specific Evaluation Details}
\label{app:task-protocols}

\paragraph{Pose.}
For each image pair we take the larger of the rotation and translation-direction errors. AUC@30 integrates the cumulative distribution of these errors up to $30^\circ$ using one-degree bins and reports the result as a percentage. We compute the root mean square absolute trajectory error (ATE) in millimetres after Sim(3) alignment, sampling every tenth frame from eight sequences each of C3VD and SCARED.
% Code: Pi3_eval/relpose/metric.py, calculate_auc_np and se3_to_relative_pose_error;
% relpose/eval_angle.py; relpose/evo_utils.py, eval_metrics.

\paragraph{Depth.}
AbsRel is the mean absolute relative depth error. The $\delta_1$ score is the fraction of valid pixels for which the ratio of the larger depth to the smaller is below 1.25. For single images, we match the predicted and reference median depths and average image metrics with weights proportional to the valid pixel counts. We also report native-scale AbsRel for \method{}. The C3VD video results in Table~\ref{tab:ablation-guardrail} use the models' native metric outputs. SCARED evaluation uses sequences from datasets 8 and 9. For SERV-CT we exclude occluded pixels from the CT-derived reference depth.
% Code: Pi3_eval/utils/depth.py, depth_evaluation and depth_read_servct;
% monodepth/eval.py; videodepth/eval.py; configs/data/depth.yaml.

\paragraph{Reconstruction.}
We reconstruct C3VD reference points from depth and camera poses. For each of eight sequences, we align predictions by Umeyama Sim(3) estimation~\citep{umeyama1991least} followed by ICP~\citep{besl1992icp}. Nearest-neighbour distances from predictions to the reference measure accuracy, and distances in the reverse direction measure completion. We compare normals at matched points and average the per-sequence medians of each metric.
% Code: Pi3_eval/datasets/c3vd_recon.py; mv_recon/eval.py and mv_recon/utils.py.
% Current ICP code uses threshold=0.1 for non-DTU data, including C3VD (mm).

\paragraph{Segmentation.}
We resize predictions to the annotation resolution by nearest-neighbour interpolation, exclude pixels labelled 255, and pool class counts across images. We report the mean IoU over background and instrument classes and the Dice score for instruments. Tissue pixels count as background in ESDSEG and are ignored in EndoVis18.
% Sources: Results_from_h20/SUMMARY_all.md Section 4;
% Results_from_h20/ctv2_main_fs/SEGMENTATION_EVAL_CORRECTION.md;
% Pi3_eval/outputs/ext_sam2_auto_ft/segmentation/comparison_provenance.json.

\subsection{Runtime and Memory}
\label{app:runtime}

We time $N$-frame inference on a single NVIDIA RTX A6000 using \esdcontact{} frames (Table~\ref{tab:runtime}). We run two warm-up passes followed by five synchronized measurements, excluding model loading and data transfer. DUSt3R includes global alignment, and Fast3R and Endo3R include CPU pose estimation. We time \method{} using a checkpoint trained with the pose supervision of the line-profile variant (\appref{app:training-data}).

\begin{table}[t]
  \centering
  \caption{\textbf{Inference on one RTX A6000.} Input dimensions are backbone height and width. Latency covers one forward pass at the listed resolution. We divide the number of frames by latency to obtain batch throughput. Peak GPU memory includes the model weights. We use the additional \method{} run at $512\times288$ to measure the effect of input resolution on speed.}
  \label{tab:runtime}
  \setlength{\tabcolsep}{3pt}
  \resizebox{0.9\linewidth}{!}{%
  \begin{tabular}{l c c cc c}
    \toprule
    Method & Input & Precision & $N=1$ latency (s) & $N=8$ latency (s) / FPS & Peak GiB ($N=8$) \\
    \midrule
    VGGT & 518$\times$294 & bf16 & 0.1141 & 0.4555 / 17.56 & 7.21 \\
    Fast3R & 288$\times$512 & bf16 & 0.0848 & 0.6681 / 11.97 & 5.19 \\
    DUSt3R+GA & 288$\times$512 & bf16 & 0.1584 & 12.5139 / 0.64 & 3.59 \\
    Endo3R & 288$\times$512 & bf16 & 0.1298 & 1.4005 / 5.71 & 2.95 \\
    VGGT-$\Omega$ & 688$\times$384 & bf16 & 0.0761 & 0.4662 / 17.16 & 5.62 \\
    DAv3 & 504$\times$280 & fp32 & 0.0519 & 0.2275 / 35.17 & 3.80 \\
    Pi3 & 910$\times$518 & bf16 & 0.1488 & 1.0926 / 7.32 & 4.37 \\
    \method{} & 912$\times$512 & bf16 & 0.1252 & 0.9529 / 8.40 & 9.02 \\
    \method{} @ long side 512 & 512$\times$288 & bf16 & 0.0786 & 0.2892 / 27.66 & 6.11 \\
    \bottomrule
  \end{tabular}}
\end{table}

At the stereo evaluation resolution of $912\times512$, \method{} processes a single frame in 0.1252\,s and eight frames in 0.9529\,s (8.40 frames/s). Reducing the long side to 512 pixels increases eight-frame throughput to 27.66 frames/s.
% Source: Results_local/speed_bench_20260924/speed.json and speed.md.

\section{Additional Contact Visualizations}
\label{app:contact-figures}

Figures~\ref{fig:app-closeups-001}--\ref{fig:app-closeups-012} show additional examples of how different models reconstruct the instrument tip and surrounding tissue during contact and hover in the three stereo validation clips. Within each row, all point clouds share the same camera intrinsics and viewpoint. We project the median tip and tissue depths along the annotated tip ray. We apply the visual criteria in Figure~\ref{fig:closeups} to the unrounded gaps. The full sequence in Figure~\ref{fig:app-timeline-012} complements these examples by showing how the gap evolves as the knife moves.

\begin{figure*}[t]
  \centering
  \includegraphics[width=\textwidth]{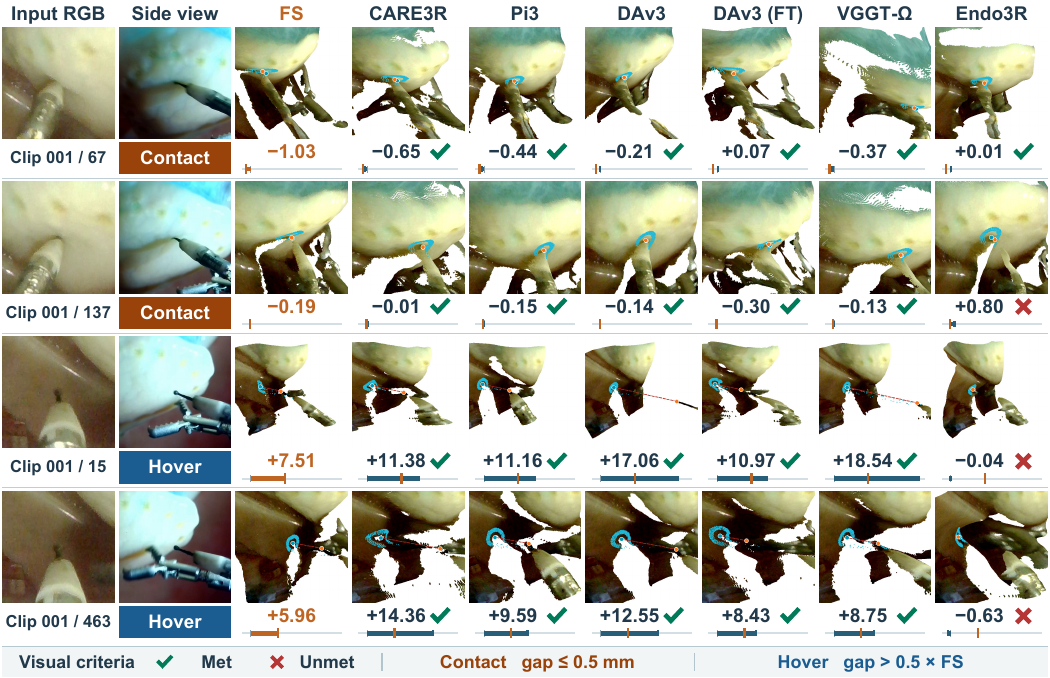}
  \caption{\textbf{Validation Clip 001.} FS and \method{} both give negative gaps at contact in frame 67. During hover in frame 463, \method{} gives $14.36$\,mm compared with $5.96$\,mm for FS.}
  \label{fig:app-closeups-001}
\end{figure*}

\begin{figure*}[t]
  \centering
  \includegraphics[width=\textwidth]{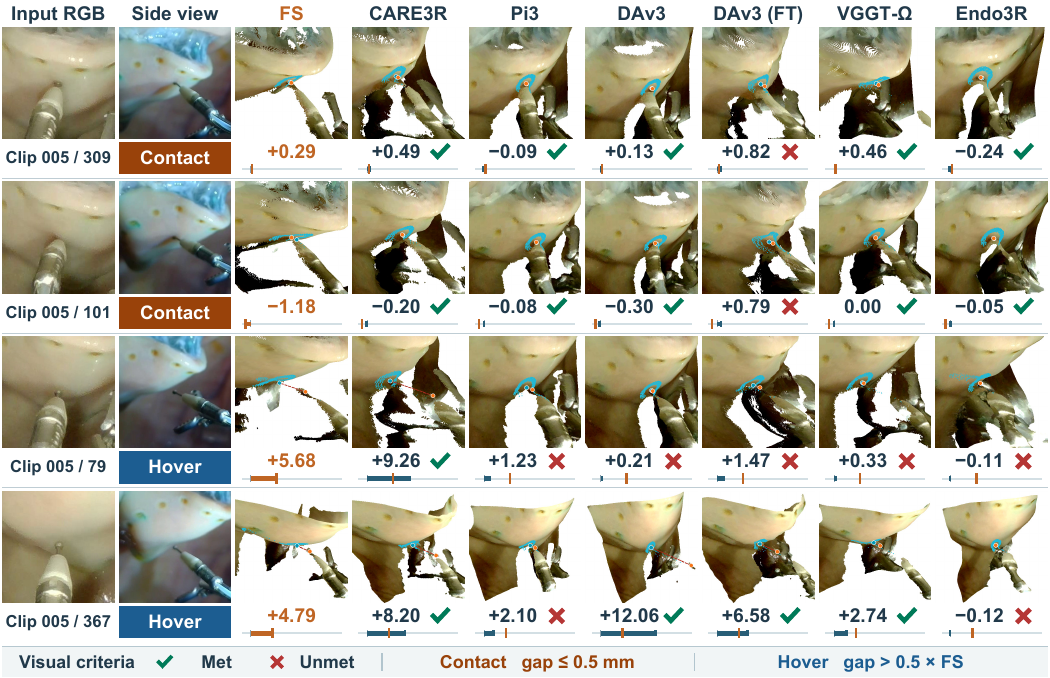}
  \caption{\textbf{Validation Clip 005.} In frame 309 the tip touches the tissue. The axial gap is $+0.49$\,mm for \method{} and $+0.29$\,mm for FS.}
  \label{fig:app-closeups-005}
\end{figure*}

\begin{figure*}[t]
  \centering
  \includegraphics[width=\textwidth]{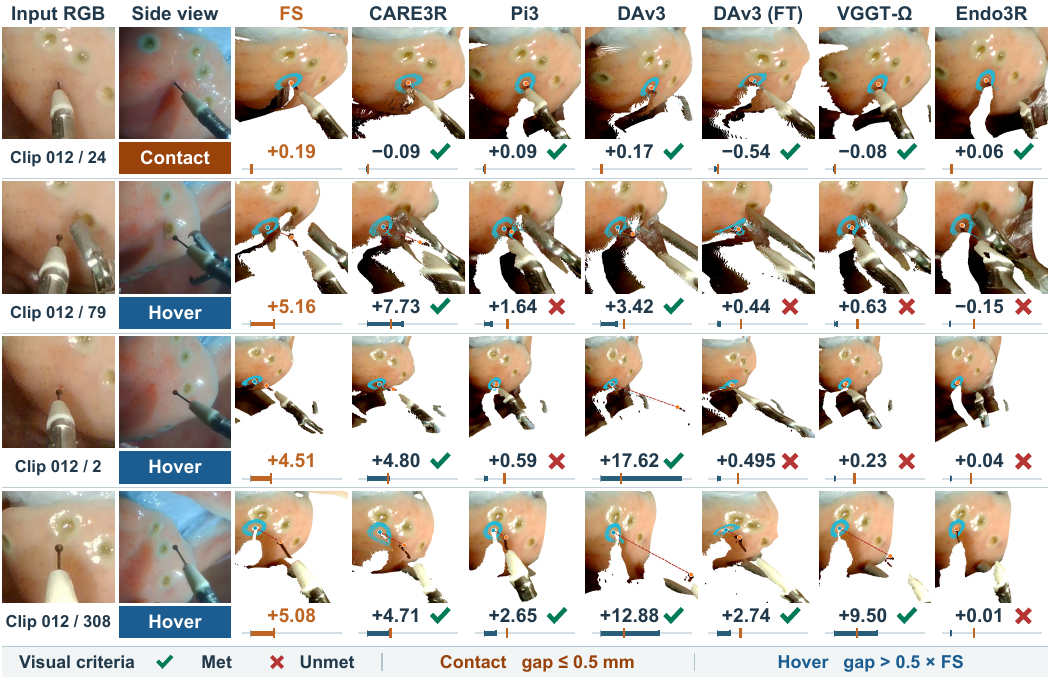}
  \caption{\textbf{Validation Clip 012.} The tip touches the tissue in frame 24. Both \method{} and FS place the tip close to the tissue surface ($-0.09$ and $+0.19$\,mm, respectively).}
  \label{fig:app-closeups-012}
\end{figure*}

\begin{figure*}[t]
  \centering
  \includegraphics[width=\textwidth]{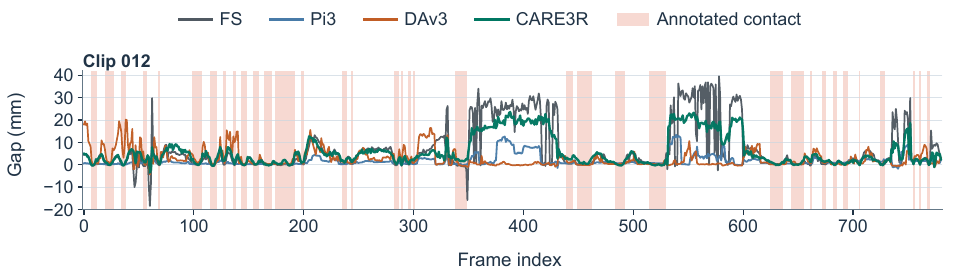}
  \caption{\textbf{Signed axial gaps on validation Clip 012.} Shading indicates annotated contact. Predictions use the same per-frame scale alignment as in Figure~\ref{fig:timeline}.}
  \label{fig:app-timeline-012}
\end{figure*}

\section{Instrument Segmentation}
\label{app:segmentation}

\begin{figure}[tp]
  \centering
  \includegraphics[width=\textwidth]{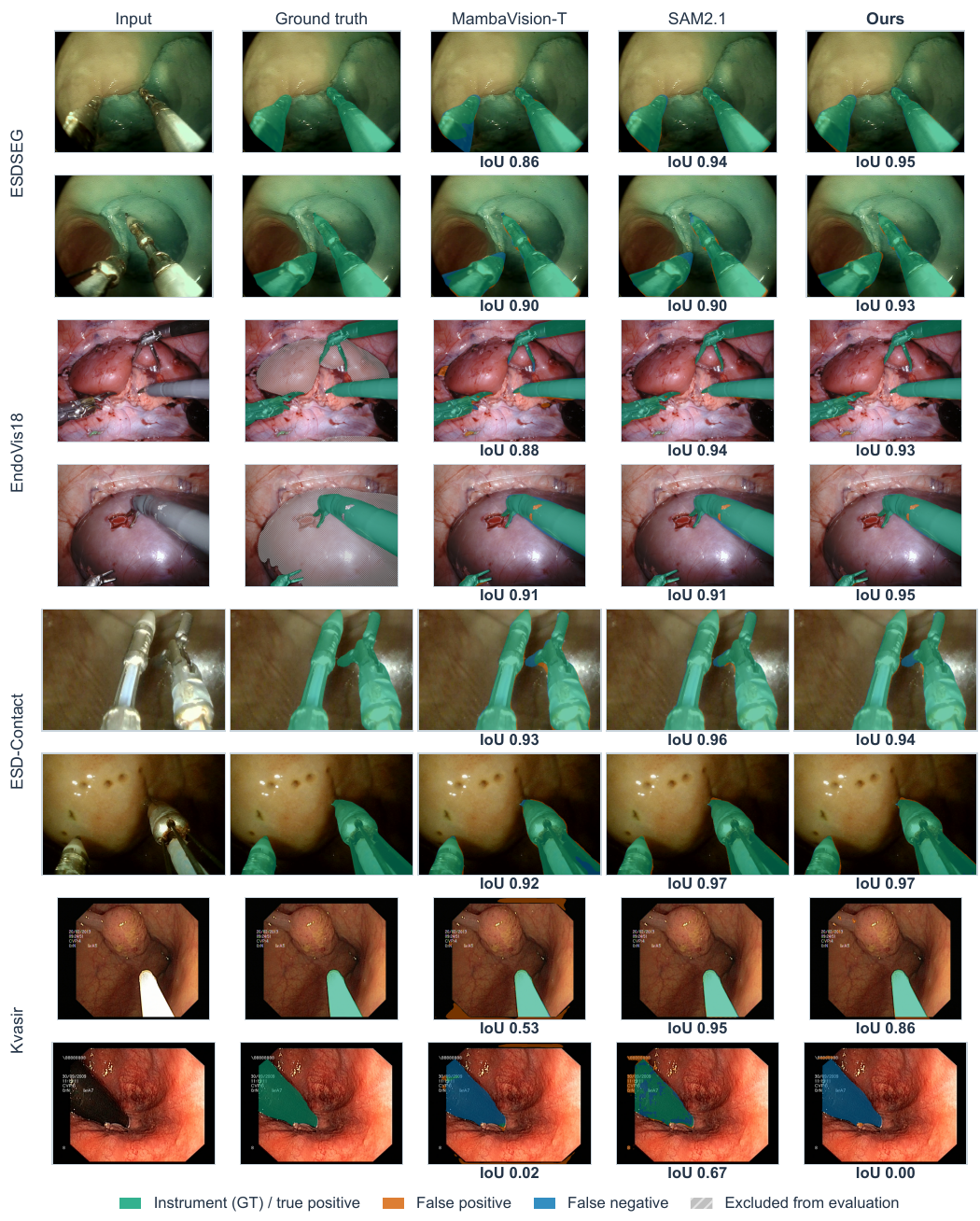}
  \caption{\textbf{Instrument segmentation.} Each pair of rows shows two examples from one dataset. In the reference masks, green denotes instrument pixels. In the predictions, green, orange, and blue mark true positives, false positives, and false negatives, respectively. Hatching marks ignored pixels. Numbers give the instrument IoU for each image. The \esdcontact{} panels show $3{:}2$ crops around the annotated instruments.}
  \label{fig:app-segmentation}
\end{figure}
% Source: reference/paper_analysis/segvis/make_segvis.py (saved predictions of ctv2_main_fs_fix,
% ext_sam2_auto_ft and ext_mamba_vision_20260925_b32; pooled metrics re-derived in sanity.json).

Table~\ref{tab:segmentation} compares the auxiliary segmentation head of \method{} with two dedicated segmenters (\appref{app:baselines}). \method{} achieves the highest mIoU and instrument Dice on ESDSEG and Kvasir-Instrument and ranks second to SAM2.1 on EndoVis18 and \esdcontact{}. In the second Kvasir example in Figure~\ref{fig:app-segmentation}, SAM2.1 recovers most of the dark instrument, while both \method{} and MambaVision-T miss much of it. Across all 590 Kvasir images, the corresponding mIoU and instrument Dice are 0.696 and 0.637 for \method{}, 0.694 and 0.626 for SAM2.1, and 0.570 and 0.388 for MambaVision-T.
% Source: Results_from_h20/SUMMARY_all.md Section 4 (ctv2_main_fs_fix rows).

\begin{table}[t]
  \centering
  \caption{\textbf{Binary instrument segmentation.} We report dataset-pooled mIoU and instrument Dice ($\uparrow$) on the four \esdcontact{} validation clips and the indicated benchmarks. Kvasir uses the official 118-image test subset and is unseen by all three models during fine-tuning. Colours follow Table~\ref{tab:contact}.}
  \label{tab:segmentation}
  \setlength{\tabcolsep}{3pt}
  \resizebox{0.9\linewidth}{!}{%
  \begin{tabular}{l cc cc cc cc}
    \toprule
    & \multicolumn{2}{c}{ESDSEG} & \multicolumn{2}{c}{EndoVis18} & \multicolumn{2}{c}{ESD-Contact} & \multicolumn{2}{c}{Kvasir (official test)} \\
    \cmidrule(lr){2-3} \cmidrule(lr){4-5} \cmidrule(lr){6-7} \cmidrule(lr){8-9}
    Method & mIoU $\uparrow$ & Inst. Dice $\uparrow$ & mIoU $\uparrow$ & Inst. Dice $\uparrow$ & mIoU $\uparrow$ & Inst. Dice $\uparrow$ & mIoU $\uparrow$ & Inst. Dice $\uparrow$ \\
    \midrule
    MambaVision-T & \thirdcell{0.8967} & \thirdcell{0.9090} & \thirdcell{0.8971} & \thirdcell{0.9141} & \thirdcell{0.9664} & \thirdcell{0.9695} & \thirdcell{0.6022} & \thirdcell{0.4516} \\
    SAM2.1 & \secondcell{0.9308} & \secondcell{0.9402} & \bestcell{0.9385} & \bestcell{0.9504} & \bestcell{0.9799} & \bestcell{0.9820} & \secondcell{0.7473} & \secondcell{0.7077} \\
    \method{} (Ours) & \bestcell{0.9557} & \bestcell{0.9626} & \secondcell{0.9078} & \secondcell{0.9252} & \secondcell{0.9777} & \secondcell{0.9800} & \bestcell{0.7568} & \bestcell{0.7238} \\
    \bottomrule
  \end{tabular}}
\end{table}

\clearpage
\section{Robustness of the Contact Results}
\label{app:robustness}

\paragraph{Temporal context and scale alignment.}
Table~\ref{tab:contact} uses non-overlapping windows of eight consecutive frames, retaining the shorter final window of each clip. We repeat inference one frame at a time for \method{}, its paired control, Pi3 and DAv3. For each window setting we evaluate native depth and depth aligned per frame to FS, recomputing valid samples in each case. We keep the monocular clip at native scale throughout. Eight-frame input improves aligned AUC by 0.0126 for \method{} and 0.0206 for Pi3, while DAv3 scores 0.0424 higher with a single frame. The aligned AUC advantage of contact and hover supervision is 0.0258 with eight frames and 0.0224 with one. The largest absolute AUC change from alignment across the eight comparisons is 0.0014.

\begin{table}[H]
  \centering
  \caption{\textbf{Window and scale sensitivity.} Mean contact AUC over four validation clips. Each forward pass processes $w$ frames. Only stereo predictions are aligned in the first two columns.}
  \label{tab:window}
  \small
  \begin{tabular}{l cccc}
    \toprule
    & \multicolumn{2}{c}{Aligned} & \multicolumn{2}{c}{Unaligned} \\
    \cmidrule(lr){2-3}\cmidrule(lr){4-5}
    Model & $w=8$ & $w=1$ & $w=8$ & $w=1$ \\
    \midrule
    \method{} & \textbf{0.9489} & \textbf{0.9363} & \textbf{0.9490} & \textbf{0.9372} \\
    w/o contact and hover terms & 0.9231 & 0.9139 & 0.9222 & 0.9132 \\
    Pi3 & 0.8746 & 0.8540 & 0.8733 & 0.8526 \\
    DAv3 & 0.7974 & 0.8398 & 0.7983 & 0.8394 \\
    \bottomrule
  \end{tabular}
\end{table}

\paragraph{Removing same-session data during contact fine-tuning.}
Clip 001 is the only validation clip from a recording session absent from training. It has the highest \method{} AUC (0.9884). The sessions of Clip 005, Clip 011 and Clip 012 contribute two, one and two training clips, respectively. To examine the effect of shared sessions during further fine-tuning, we start from the same trained model and optimize for 16,000 additional steps. The control (CTRL) uses all ten training clips, while each session exclusion (SD) omits the training clips from one session. All variants share the same earlier training. CTRL changes mean AUC from 0.9489 to 0.9436 (paired difference $-0.0053$, 95\% interval $[-0.0109,-0.0007]$).

\begin{table}[H]
  \centering
  \caption{\textbf{Removing training clips from the target session.} Changes in contact AUC relative to CTRL (seed 42) are shown for the target validation clip and the mean of the other three. Brackets give paired 95\% bootstrap intervals. The last column gives the mean AUC over all four clips.}
  \label{tab:session-disjoint}
  \small\setlength{\tabcolsep}{2pt}
  \resizebox{\linewidth}{!}{\begin{tabular}{l c c c c}
    \toprule
    & & \multicolumn{2}{c}{AUC change from CTRL} & Mean \\
    \cmidrule(lr){3-4}
    Arm (seed) & Validation clip & Target & Other three & AUC \\
    \midrule
    SD04 (42) & Clip 005 & $-0.0075\,[-0.0136,-0.0019]$ & $+0.0023\,[-0.0036,+0.0099]$ & 0.9435 \\
    SD08 (42) & Clip 011 & $-0.0065\,[-0.0183,+0.0056]$ & $-0.0065\,[-0.0119,-0.0011]$ & 0.9372 \\
    SD08 (43) & Clip 011 & $-0.0136\,[-0.0250,-0.0021]$ & $-0.0077\,[-0.0142,-0.0012]$ & 0.9345 \\
    SD08 (44) & Clip 011 & $-0.0039\,[-0.0159,+0.0085]$ & $-0.0072\,[-0.0127,-0.0028]$ & 0.9373 \\
    SD09 (42) & Clip 012 & $-0.0066\,[-0.0165,+0.0026]$ & $-0.0098\,[-0.0221,-0.0002]$ & 0.9347 \\
    \bottomrule
  \end{tabular}}
\end{table}

Excluding session 04 reduces AUC on Clip 005 by 0.0075 and increases the mean over the other three clips by 0.0023 (Table~\ref{tab:session-disjoint}). For SD08 the reduction on the target clip ranges from 0.0039 to 0.0136 over three seeds, with a standard deviation of 0.0016 in the four-clip mean. SD09 excludes the only session with resistance recordings, so session identity and the availability of resistance measurements vary together.

\paragraph{Uncertainty estimates.}
We compute percentile intervals from 5,000 bootstrap replicates (seed 0). We resample clips with replacement and then resample frames within each state, preserving the state counts of each sampled clip. Paired comparisons use the same draws for both models. For a single target clip, we resample only frames. The 95\% interval for the four-clip mean AUC of \method{} is $[0.916,0.978]$.

\section{Limitations}
\label{app:limitations}

\esdcontact{} contains ex-vivo porcine recordings from nine sessions. The four validation clips informed the design of the supervision and the annular gap measurement. Their small number and the temporal dependence of nearby frames limit the precision of the uncertainty estimates. The session and seed comparisons in \appref{app:robustness} cover additional fine-tuning from a common checkpoint. Generalization across patients, instruments, camera systems, and operating conditions remains open.

The contact benchmark assumes annotated tips and masks, and the stereo evaluation uses FS for scale alignment. Errors in localization or scale can therefore affect downstream contact estimates. Tissue slope, occlusion, and deformation can make a small axial gap ambiguous as an indicator of physical contact. A light touch and firm compression can produce similar gaps as the tissue moves with the tip. The resistance signal helps identify electrical contact but does not quantify pressure.

\section{Additional Ablations}
\label{app:additional-ablations}

\paragraph{FLOOR, REL, and NORM.}
To study surface smoothness (Table~\ref{tab:cumulative-ablation}), we start from a common checkpoint trained for 8,000 steps with FS depth and no contact supervision. Each variant uses a fresh optimizer, the same data mixture and 8,000 further steps on two GPUs (seed 42). FLOOR has little effect on normal dispersion. REL reduces instrument dispersion from $28.0^\circ$ to $25.6^\circ$. With NORM it falls to $16.2^\circ$ on instruments and $17.3^\circ$ on tissue.
% Source: Results_from_h20/SUMMARY_all.md, Section 9; Pi3_train/experiments/ctv2_fs_cumulative_run.md.

\begin{table}[H]
  \centering
  \caption{\textbf{Surface smoothness.} The median angle between predicted normals and their $5\times5$-smoothed counterparts decreases as surfaces become smoother.}
  \label{tab:cumulative-ablation}
  \setlength{\tabcolsep}{3pt}
  \resizebox{0.9\linewidth}{!}{%
  \begin{tabular}{l ccccc cc}
    \toprule
    & \multicolumn{5}{c}{Modules} & \multicolumn{2}{c}{Normal dispersion ($^\circ$) $\downarrow$} \\
    \cmidrule(lr){2-6} \cmidrule(lr){7-8}
    Arm & Contact/hover & PROFILE & FLOOR & REL & NORM & Tissue & Instrument \\
    \midrule
    FS reference & & & & & & 4.6 & 5.0 \\
    \midrule
    A & \checkmark & \checkmark & & & & 21.3 & 28.1 \\
    B & \checkmark & \checkmark & \checkmark & & & 21.3 & 28.0 \\
    C & \checkmark & \checkmark & \checkmark & \checkmark & & 21.3 & 25.6 \\
    D & \checkmark & \checkmark & \checkmark & \checkmark & \checkmark & 17.3 & 16.2 \\
    \bottomrule
  \end{tabular}}
\end{table}

\paragraph{Other tasks.}
Across these variants, depth AbsRel ranges from 0.0760 to 0.0770 on C3VD and from 0.0455 to 0.0462 on SCARED (Table~\ref{tab:ablation-guardrail}).
% Source: Results_from_h20/SUMMARY_all.md, Section 9.2.

\begin{table}[H]
  \centering
  \caption{\textbf{Conventional metrics for variants A--D in Table~\ref{tab:cumulative-ablation}.} Single images use median scaling unless marked absolute. Video uses metric depth. AUC@30 is in percent and aligned ATE in mm. C3VD uses per-sequence medians for reconstruction. Segmentation follows \appref{app:task-protocols} with all 590 Kvasir images.}
  \label{tab:ablation-guardrail}
  \setlength{\tabcolsep}{4pt}
  \resizebox{0.9\linewidth}{!}{%
  \begin{tabular}{l cccc}
    \toprule
    Metric & A & B & C & D \\
    \midrule
    C3VD single-image AbsRel $\downarrow$ & 0.0761 & 0.0767 & 0.0770 & 0.0760 \\
    SCARED single-image AbsRel $\downarrow$ & 0.0459 & 0.0462 & 0.0459 & 0.0455 \\
    C3VD single-image AbsRel, absolute $\downarrow$ & 0.1446 & 0.1480 & 0.1487 & 0.1462 \\
    C3VD video AbsRel, metric $\downarrow$ & 0.1544 & 0.1574 & 0.1569 & 0.1579 \\
    SERV-CT AbsRel (zero-shot) $\downarrow$ & 0.0545 & 0.0543 & 0.0540 & 0.0530 \\
    Pose AUC@30, C3VD / SCARED $\uparrow$ & 62.69 / 65.65 & 63.05 / 65.68 & 62.86 / 65.81 & 62.81 / 65.92 \\
    ATE, C3VD / SCARED (mm) $\downarrow$ & 1.012 / 2.329 & 1.011 / 2.335 & 1.020 / 2.327 & 1.016 / 2.314 \\
    C3VD Acc.-med. / Comp.-med. (mm) $\downarrow$ & 1.812 / 4.752 & 1.808 / 4.735 & 1.808 / 4.759 & 1.800 / 4.733 \\
    C3VD N.C.-med. $\uparrow$ & 0.713 & 0.714 & 0.714 & 0.719 \\
    Seg.\ mIoU, ESDSEG / EndoVis18 $\uparrow$ & 0.919 / 0.944 & 0.918 / 0.944 & 0.919 / 0.944 & 0.915 / 0.944 \\
    Seg.\ mIoU, ESD-Contact / Kvasir $\uparrow$ & 0.978 / 0.706 & 0.978 / 0.708 & 0.978 / 0.707 & 0.978 / 0.704 \\
    \bottomrule
  \end{tabular}}
\end{table}

\fi

\end{document}